\documentclass[10pt,twocolumn,letterpaper]{article}

\usepackage[pagenumbers]{cvpr}

\usepackage{colortbl}
\usepackage{multirow}
\usepackage{makecell}
\usepackage{tikz}
\usepackage{pifont}
\usepackage[most]{tcolorbox}

\definecolor{rbTeal}{HTML}{0A7C76}
\definecolor{rbTealDark}{HTML}{075E59}
\definecolor{rbTealBg}{HTML}{E9F4F2}
\definecolor{rbTealMid}{HTML}{BFE0DB}
\definecolor{rbInk}{HTML}{14283D}
\definecolor{rbInkSoft}{HTML}{3E5064}
\definecolor{rbMuted}{HTML}{7A8896}
\definecolor{rbRule}{HTML}{E1E7EA}
\definecolor{rbCard}{HTML}{F7FAFA}
\definecolor{rbGroup}{HTML}{F2F5F6}
\definecolor{rbBase}{HTML}{A3ADB9}
\definecolor{rbSpeed}{HTML}{E0A347}
\definecolor{rbSkip}{HTML}{6A8FBF}
\definecolor{rbTrim}{HTML}{9B7BB5}

\newcommand{\methodname}{StriPE\xspace}

\newcommand{\mBase}{Baseline}
\newcommand{\mSpeed}{SpeedAug~\cite{speedaug}}
\newcommand{\mSkip}{SkiP-VLA~\cite{skip}}
\newcommand{\mTrim}{PolicyTrim~\cite{policytrim}$^\ddagger$}
\newcommand{\mOurs}{\textbf{\color{rbTealDark}\methodname (ours)}}

\newcommand{\oursrow}{\rowcolor{rbTealBg}}
\newcommand{\best}[1]{\textbf{#1}}
\newcommand{\second}[1]{\underline{#1}}

\newcommand{\deltarow}[1]{{\scriptsize\color{rbTeal}#1}}
\newcommand{\hdr}[1]{{\color{rbInk}\textbf{#1}}}
\newcommand{\sub}[1]{{\scriptsize\color{rbMuted}#1}}
\newcommand{\lowerbetter}{\scalebox{0.85}{$\downarrow$}}
\newcommand{\higherbetter}{\scalebox{0.85}{$\uparrow$}}
\newcommand{\grouprule}{\arrayrulecolor{rbRule}\midrule\arrayrulecolor{black}}
\newcommand{\yes}{{\color{rbTeal}\ding{51}}}
\newcommand{\no}{{\color{rbMuted}\ding{55}}}
\newcommand{\softcmidrule}[1]{\arrayrulecolor{rbTealMid}\cmidrule(lr){#1}\arrayrulecolor{black}}
\newcommand{\tealcmidrule}[1]{\arrayrulecolor{rbTeal}\cmidrule[0.7pt](lr){#1}\arrayrulecolor{black}}

\newcommand{\pill}[2][rbTeal]{\tikz[baseline=(p.base)]\node[fill=#1,text=white,rounded corners=2.2pt,inner xsep=2.6pt,inner ysep=1.1pt,font=\scriptsize\bfseries\itshape](p){#2};}
\newcommand{\ILpill}{\pill[rbTealDark]{SFT}}
\newcommand{\RLpill}{\pill{RL}}

\newtcolorbox{takeaway}{enhanced,breakable=false,colback=rbTealBg,colframe=rbTealBg,boxrule=0pt,arc=2.5pt,
  left=6pt,right=6pt,top=3.5pt,bottom=3.5pt,before skip=6pt,after skip=6pt,
  borderline west={1.8pt}{0pt}{rbTeal},fontupper=\small\color{rbInk}}

\definecolor{cvprblue}{rgb}{0.21,0.49,0.74}
\usepackage[breaklinks,colorlinks,allcolors=cvprblue]{hyperref}

\def\confName{CVPR}
\def\confYear{2027}

\title{\methodname: A Phase-Aware Two-Stage Training Framework for\\Effective and Efficient Robotic Manipulation}

\author{
Mingtong Dai$^{1,2,7,8}$\quad
Lingbo Liu$^{2}$\thanks{Corresponding author.}\quad
Zhouxia Wang$^{3}$\quad
Guanqi Peng$^{4}$\quad
Yongjie Bai$^{3}$\\
Zejia Liu$^{5,8}$\quad
Feng Yan$^{6,8}$\quad
Heng Yang$^{8}$\quad
Chunjie Chen$^{1}$\quad
Xinyu Wu$^{1}$\\[0.6em]
{\small $^{1}$Shenzhen Institutes of Advanced Technology, Chinese Academy of Sciences\quad $^{2}$Peng Cheng Laboratory}\\
{\small $^{3}$Sun Yat-sen University\quad $^{4}$Southern University of Science and Technology\quad $^{5}$The University of Hong Kong}\\
{\small $^{6}$Xi'an Jiaotong University\quad $^{7}$University of Chinese Academy of Sciences\quad $^{8}$ENACTA-AI}
}

\begin{document}
\maketitle
\begin{abstract}
Vision-language-action (VLA) models enable generalist robotic manipulation, yet every action carries a dual cost: invoking a multi-billion-parameter backbone per policy call and consuming physical time per control step.
VLAs are commonly adapted via supervised fine-tuning (SFT) followed by reinforcement learning (RL) post-training, yet existing methods fail to couple both stages around trajectory phases: prior phase-aware acceleration is confined to offline SFT, whereas two-stage pipelines imitate demonstrations conservatively and perturb all actions in an action chunk uniformly during RL.
To address this, we propose \textbf{\methodname} (\textbf{Stri}de Resampling and \textbf{P}hase-Guided \textbf{E}xploration), a phase-aware two-stage training framework that couples SFT and RL through a shared trajectory decomposition into free-space \emph{transit} and contact-rich \emph{interaction} phases.
First, during SFT, phase-aware stride resampling trains the policy to dynamically skip across transit phases while densely refining actions in interaction phases.
Next, leveraging intermediate representations of the frozen VLA backbone, we train a lightweight phase head to predict step-wise interaction probabilities across each action chunk.
Finally, guided by these predictions during PPO, \methodname reallocates a fixed exploration budget toward contact-critical steps to improve exploration efficiency without deployment overhead.
Extensive simulation and real-robot experiments show that \methodname achieves the highest success rates after SFT with up to 40\% fewer control steps and 39\% fewer policy calls, and on challenging tasks RL post-training substantially boosts reliability, matching or surpassing strong RL baselines with markedly higher execution efficiency.
\end{abstract}

\section{Introduction}
\label{sec:intro}

Vision-language-action (VLA) models~\cite{openvla,pi0,pi05,gr00t} have advanced rapidly as generalist policies for robotic manipulation, mapping multimodal observations and language instructions to sequences of robot actions.
However, deploying VLAs for both effective and efficient manipulation faces a dual action cost: each predicted action chunk runs a forward pass through a multi-billion-parameter backbone, and each executed control step consumes physical time.
Compute-centric acceleration such as token pruning, feature caching, and early exit~\cite{vlacache,efficientvla,deervla} reduces per-call latency, yet leaves execution speed and total step and call counts unchanged.
Completing tasks in fewer steps and calls without sacrificing precision is possible because manipulation trajectories consist of phases with distinct precision demands: free-space \emph{transit} is predictable and tolerates large strides, whereas alignment and contact-rich \emph{interaction} require dense closed-loop control~\cite{skip}.

Modern VLAs increasingly adopt a two-stage recipe, adapting pretrained backbones via supervised fine-tuning (SFT) on demonstrations followed by reinforcement learning (RL) post-training~\cite{simplevlarl,rlinfvla,vlarl,pistar06}.
Existing efficiency methods mostly act within a single stage by resampling demonstrations during SFT~\cite{hydra,demospeedup,skip,autospeed,tempovla,speedprior}, modulating deployment speed~\cite{sail,realtimevla2}, or adding efficiency rewards during RL~\cite{policytrim,speeduppatch}.
However, existing approaches fail to couple SFT and RL around trajectory phases to jointly advance effectiveness and efficiency.
Most demonstration resampling methods target efficiency within SFT alone~\cite{demospeedup,autospeed,tempovla,speedprior}, and while phase-aware SFT such as SkiP~\cite{skip} improves both effectiveness and efficiency, it remains confined to offline SFT without closed-loop refinement for harder tasks and skips each transit phase in a single deterministic step without speed diversity for subsequent RL.
Conversely, two-stage pipelines incorporate RL without phase structure when balancing effectiveness and efficiency: standard PPO improves task success while keeping episode length nearly unchanged even with per-step penalties (\cref{sec:exp:pace}), whereas two-stage efficiency methods such as PolicyTrim~\cite{policytrim} and SpeedAug~\cite{speedaug} either extend open-loop execution windows or scale speed globally without phase-specific designs for contact precision, perturbing all actions in an action chunk uniformly during exploration.

\begin{figure*}[t]
  \centering
  \includegraphics[width=\textwidth]{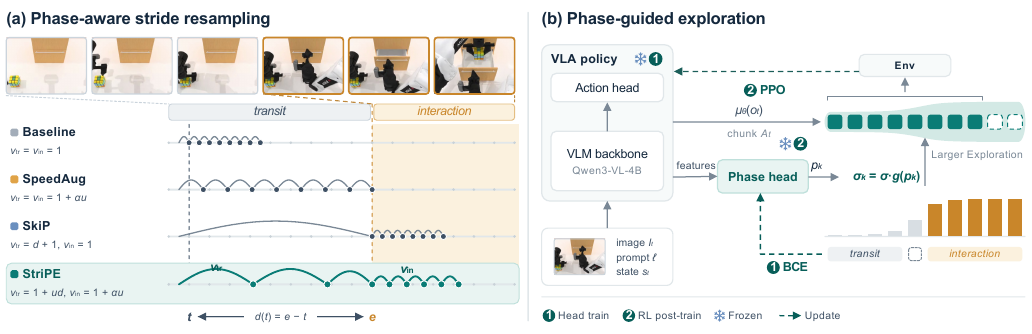}
  \vspace{-1.5em}
  \caption{\textbf{Overview of \methodname.} \emph{(a)} Phase-aware stride resampling selects the demonstration query indices $q_k$ supervising an action chunk during SFT. Transit phases are traversed with large strides reaching up to the next interaction entrance $e$, while interaction phases retain dense strides, coupled through a shared random factor $u$. Standard SFT (Baseline), SpeedAug, and SkiP are special cases. \emph{(b)} After SFT, a lightweight phase head $h_\psi$ is trained on frozen VLA features using phase labels from stride resampling, masking boundary steps (dashed). During PPO, $h_\psi$ remains frozen and scales each chunk step's exploration noise by its predicted interaction probability $p_k$ under a matched variance budget.}
  \label{fig:method}
  \vspace{-0.6em}
\end{figure*}

To bridge this gap, we propose \textbf{\methodname} (\textbf{Stri}de Resampling and \textbf{P}hase-Guided \textbf{E}xploration), a phase-aware two-stage VLA training framework that couples SFT and RL through a shared offline decomposition of trajectories into free-space \emph{transit} and contact-rich \emph{interaction} phases~\cite{skip}, as illustrated in \cref{fig:method}.
During SFT, \emph{phase-aware stride resampling} (hereafter \emph{stride resampling}) resamples demonstrations using a shared random factor that assigns large strides to skip rapidly through transit phases while keeping small, dense strides for fine control in interaction phases.
This formulation unifies standard SFT, SpeedAug, and SkiP as special cases (\cref{tab:special}), establishing high execution speed from the outset while providing smooth multi-speed supervision suited for closed-loop RL post-training.
To carry phase awareness into RL, we leverage intermediate representations from the frozen VLA backbone to train a lightweight phase head using phase labels induced by stride resampling.
During PPO, \emph{phase-guided exploration} uses the frozen phase head's step-wise interaction probabilities to reallocate a calibrated exploration budget toward contact-critical steps without inflating total perturbation energy, and discards the phase head at test time with zero inference overhead.

We evaluate \methodname within StarVLA~\cite{starvla} on Qwen3-VL-4B~\cite{qwen3vl} across 50 bimanual tasks on RoboTwin~2.0~\cite{robotwin2} and 24 dexterous humanoid tasks on RoboCasa-GR1~\cite{robocasa,gr00t}, as well as on a physical robot with $\pi_{0.5}$~\cite{pi05}.
Alongside success rate, control steps, and policy calls, we evaluate the budgeted success rate $F(b)$, the fraction of episodes solved within $b$ control steps.
Across both simulation benchmarks, \methodname achieves the highest SFT success rates with the fewest steps and policy calls, cutting both by roughly 40\% on RoboTwin~2.0 and solving $4.2\times$ as many episodes under tight step budgets.
On challenging task subsets where SFT leaves substantial room for improvement, RL post-training markedly elevates reliability, matching or surpassing strong RL baselines in task success while converging $2.1\times$ faster than standard PPO and maintaining high execution efficiency.

Our contributions are threefold:
\begin{itemize}
  \item We analyze how SFT and RL distinctly govern manipulation efficiency and effectiveness, showing that standard RL preserves the conservative execution speed of SFT even under step penalties and motivating a phase-coupled two-stage design.
  \item We propose \textbf{\methodname}, which couples phase-aware stride resampling in SFT, unifying standard SFT, SpeedAug, and SkiP, with budget-preserving phase-guided exploration in RL via a lightweight phase head that adds zero deployment overhead.
  \item Extensive experiments across 74 simulation tasks and real-robot deployment demonstrate that \methodname consistently improves task success while substantially reducing control steps, policy calls, and execution time.
\end{itemize}

\section{Related Work}
\label{sec:related}

\paragraph{VLA models and RL post-training.}
VLA models adapt pretrained vision-language backbones to output robot actions, either as autoregressive tokens~\cite{openvla} or as continuous action chunks~\cite{act,diffusionpolicy} via parallel regression or flow matching~\cite{openvlaoft,pi0,pi05,gr00t,starvla}.
Following supervised fine-tuning (SFT) on demonstrations, VLAs are increasingly post-trained with RL in simulation~\cite{simplevlarl,rlinfvla,vlarl,dvlarl} or the real world~\cite{pistar06} to improve task completion.
However, existing two-stage VLA pipelines focus primarily on task completion: SFT inherits the conservative execution speed of demonstrations, which standard RL post-training leaves largely unchanged (\cref{sec:exp:pace}), and RL perturbs all actions in an action chunk with uniform exploration noise.
\methodname instead couples both stages around trajectory phases, establishing adaptive execution speed during SFT and reallocating exploration variance toward contact-critical steps during RL.

\paragraph{VLA inference acceleration.}
Inference methods prune or cache visual tokens~\cite{vlacache,efficientvla}, exit early from the backbone~\cite{deervla}, or adapt compute to action context~\cite{ac2vla}. VLA-Rolling~\cite{vlarolling} warm-starts denoising from the unexecuted tail of the previous chunk.
Fast-VLA~\cite{fastvla} runs a frozen VLM once per episode and supplies its key-value task memory to a lightweight feedback policy, while VLA-ULAP~\cite{vlaulap} interleaves cloud VLA calls with local action prediction.
Inference-time chunking methods adapt how many actions execute before replanning, using action entropy~\cite{adaptivechunk} or phase-dependent kinematics~\cite{pace}.
\methodname increases the amount of physical progress made per control step, reducing both executed steps and policy calls.

\paragraph{Execution speed and temporal abstraction.}
Policies trained via standard SFT inherit the conservative speed of human or planner demonstrations.
One line of work alters the action space: waypoint methods compress trajectories into sparse geometric subgoals~\cite{awe}, and HYDRA~\cite{hydra} switches between sparse waypoints in free space and dense actions during contact.
A second line resamples demonstrations or modulates deployment speed. DemoSpeedup~\cite{demospeedup} accelerates low-precision segments via action entropy, SkiP~\cite{skip} skips predictable segments directly to the next interaction, and AutoSpeed~\cite{autospeed} learns stage-adaptive speeds. AdaTempo~\cite{adatempo} resamples aligned demonstrations using a shared speed profile, and ISR~\cite{isr} uses velocity and acceleration to resample demonstrations while preserving fine motion.
TempoVLA~\cite{tempovla} conditions the policy on a requested speed. Moon et al.~\cite{speedprior} resample demonstrations offline using a learned speed prior and train the policy to predict speed channels for deployment. SAIL~\cite{sail} and Realtime-VLA~V2~\cite{realtimevla2} modulate speed at test time, and RoboPace~\cite{robopace} retimes predicted chunks online under contact-dependent speed limits.
A third line optimizes efficiency with RL. SpeedAug~\cite{speedaug} fine-tunes visuomotor policies trained with phase-agnostic speed augmentation, and PolicyTrim~\cite{policytrim} uses two-stage RL rewards to extend execution windows and trim steps. SpeedTuning~\cite{speedtuning} learns a lightweight speed module for an existing policy, while Speedup Patch~\cite{speeduppatch} trains an offline-RL downsampling scheduler over a frozen policy.
\methodname bridges the above three directions within a unified two-stage framework: it generalizes standard SFT, global speed augmentation, and phase-aware skipping under a single stride resampling formulation (\cref{tab:special}), and carries the same phase structure into RL post-training via a lightweight phase head to guide exploration on large pretrained VLAs.

\section{Method}
\label{sec:method}

Achieving both effective and efficient manipulation requires allocating physical control steps and RL exploration according to trajectory structure rather than uniformly across time.
\methodname couples SFT and RL post-training through a shared decomposition of each trajectory into free-space \emph{transit} phases, where motion is smooth and predictable, and contact-rich \emph{interaction} phases, where alignment and manipulation demand fine closed-loop control (\cref{fig:method}).
During SFT, stride resampling skips rapidly across transit phases while keeping dense supervision during interaction to establish adaptive execution speed.
Next, a lightweight phase head is trained on intermediate representations of the frozen VLA backbone to predict step-wise interaction probabilities across each action chunk, which then guide PPO to reallocate a fixed exploration budget toward contact-critical steps during RL post-training.

\subsection{Preliminaries and phase decomposition}
\label{sec:method:prelim}

A chunked VLA policy $\pi_\theta$ maps an observation $o_t$, comprising camera views, a language instruction, and optional proprioceptive state $s_t$, to an action chunk of $H$ future actions $A_t=(a_t^1,\dots,a_t^H)\in\mathbb{R}^{H\times d_a}$, executing the first $E\le H$ actions before the next policy call.
Given a demonstration with action sequence $(a_0,\dots,a_L)$ of length $L+1$, SFT at frame $t\in\{0,\dots,L\}$ supervises $A_t$ with resampled targets $(\tilde a(q_1),\dots,\tilde a(q_H))$ evaluated at non-decreasing \emph{query indices} $q_1,\dots,q_H\ge t$.
For fractional or out-of-range indices, we clamp $\bar q_k=\min(q_k,L)$ and linearly interpolate $\tilde a(q_k)=(1-\omega_k)a_{\lfloor\bar q_k\rfloor}+\omega_k a_{\lceil\bar q_k\rceil}$ with $\omega_k=\bar q_k-\lfloor\bar q_k\rfloor$.
Standard SFT sets $q_k=t+k-1$ for $k=1,\dots,H$, advancing one demonstration frame per control step everywhere.

\paragraph{Trajectory phase decomposition.}
We partition each demonstration offline into transit and interaction phases using Motion Spectrum Keying (MSK)~\cite{skip}, which marks high-frequency velocity segments and kinematic events such as gripper transitions as interaction without manual labels.
Let $y_\tau\in\{0,1\}$ indicate whether frame $\tau\in\{0,\dots,L\}$ lies in an interaction phase ($y_\tau=1$) or a transit phase ($y_\tau=0$).
For any transit frame $t$ ($y_t=0$), let $e(t)=\min\{\tau>t : y_\tau=1\}$ be the entrance frame of the next interaction phase (or $L$ if none follows), with remaining transit length $d(t)=e(t)-t$; for an interaction frame ($y_t=1$), we set $e(t)=t-1$ and $d(t)=0$.
We write $e$ and $d$ when $t$ is clear from context.

\subsection{Phase-aware stride resampling}
\label{sec:method:il}

Stride resampling adjusts temporal resolution solely through the SFT query indices, leaving the model architecture and inference pipeline unchanged.
For each training sample $(o_t,t)$, we sample a shared continuous random factor $u\sim\mathcal U(0,1)$ to define coupled fractional strides,
\begin{equation}
  v_{\mathrm{tr}} = 1 + u\,d(t), \qquad v_{\mathrm{in}} = 1 + \alpha\,u,
  \label{eq:stride}
\end{equation}
where $\alpha\ge 0$ controls the maximum interaction speedup $1+\alpha$.
Starting from virtual anchor $q_0=t-1$, both transit and interaction starts follow a single recurrence for $k=1,\dots,H$:
\begin{equation}
  q_k = \begin{cases}
    \min(q_{k-1}+v_{\mathrm{tr}},\,e), & q_{k-1} < e,\\
    q_{k-1}+v_{\mathrm{in}}, & q_{k-1} \ge e.
  \end{cases}
  \label{eq:query}
\end{equation}
Note that $v_{\mathrm{tr}},v_{\mathrm{in}}\in\mathbb{R}_+$ take continuous values rather than integers, evaluated at fractional frame positions via the linear interpolation in \cref{sec:method:prelim}: when $y_t=0$ ($q_0<e$), the chunk skips smoothly across the remaining transit up to $e$ before switching to $v_{\mathrm{in}}$, whereas when $y_t=1$ ($q_0=e$), every step advances directly by $v_{\mathrm{in}}$ ($q_k=t+k\,v_{\mathrm{in}}-1$).
In all experiments, we set $\alpha=2$ (interaction speedup up to $3\times$) to match SpeedAug~\cite{speedaug}, ensuring that performance gains stem strictly from phase-aware structure.
Predictable transit is thus compressed across a continuous range up to a single skip to $e$, while contact-rich segments retain dense supervision within $[1,1+\alpha]$ frames per step, with the shared $u$ maintaining coherent within-chunk kinematics for subsequent RL post-training.

\begin{table}[t]
\centering
\small
\setlength{\tabcolsep}{2.6pt}
\renewcommand{\arraystretch}{1.1}
\begin{tabular}{@{}l cc cc@{}}
\toprule
\multirow{2}{*}[-0.15em]{Method} & \multicolumn{2}{c}{Stride per control step} & \multicolumn{2}{c}{Sampling} \\
\arrayrulecolor{rbTeal}\cmidrule[0.7pt](lr){2-3}\cmidrule[0.7pt](l){4-5}\arrayrulecolor{black}
 & transit $v_{\mathrm{tr}}$ & interaction $v_{\mathrm{in}}$ & phase-aware & random \\
\midrule
\mBase  & $1$ & $1$ & \no & \no \\
\mSpeed & $1+\alpha u$ & $1+\alpha u$ & \no & \yes \\
\mSkip  & $d+1$ & $1$ & \yes & \no \\
\grouprule
\oursrow
\textbf{\color{rbTealDark}\methodname} & $1+u\,d$ & $1+\alpha u$ & \yes & \yes \\
\bottomrule
\end{tabular}
\vspace{-0.4em}
\caption{\textbf{Stride resampling strategies as special cases of \cref{eq:stride}.} $d=d(t)$ is the remaining transit length, $\alpha\ge 0$ controls the maximum interaction speedup $1+\alpha$ ($\alpha=2$), and $u\sim\mathcal U(0,1)$ is sampled once per training example. SpeedAug applies $v_{\mathrm{in}}$ everywhere regardless of phase.}
\label{tab:special}
\vspace{-0.8em}
\end{table}

Existing demonstration resampling strategies emerge as special cases of \cref{eq:stride,eq:query} (\cref{tab:special}).
Because all four strategies share identical architectures, demonstrations, and optimization schedules, our comparisons in \cref{sec:exp} isolate how temporal supervision governs both SFT performance and RL post-training gains.

\subsection{Phase-guided exploration}
\label{sec:method:rl}

\paragraph{Lightweight phase head.}
To carry phase awareness into RL without modifying the policy's forward pass, we attach a lightweight phase head $h_\psi$ with 2M parameters to the frozen VLA backbone (\cref{fig:method}b, \cref{fig:phasehead}).
For each chunk step $k\in\{1,\dots,H\}$, a learned action query, offset by a linear projection of $s_t$ when robot state is provided, cross-attends to the detached final-layer VLM tokens; concatenating the query residual with the attended context, a two-layer GELU MLP outputs the interaction probability $p_k(o_t)\in(0,1)$.
After SFT, we freeze $\pi_\theta$ and train $h_\psi$ with binary cross-entropy on the same resampled demonstration stream: under each sampled factor $u$, chunk step $k$ inherits the phase label $y_{\lfloor q_k\rfloor}$ of its supervising frame, masking out steps that straddle a phase boundary or exceed $L$.
Because varying $u$ maps $(o_t,k)$ across candidate future positions, $p_k(o_t)$ estimates the posterior probability that step $k$ falls in an interaction phase.
During RL, $h_\psi$ runs once per policy call, remains frozen, and is discarded at deployment.

\IfFileExists{figures/phase_head_arch.pdf}{%
\begin{figure}[t]
  \centering
  \includegraphics[width=\columnwidth]{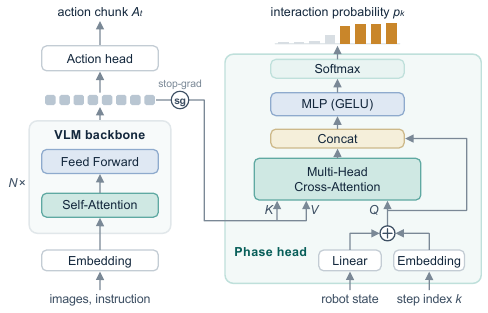}
  \vspace{-1.4em}
  \caption{\textbf{Phase head architecture.} Learned action queries, offset by the projected robot state, cross-attend to final-layer VLM tokens behind a stop-gradient (sg). Each attended context is concatenated with its query residual and mapped by a GELU MLP and Softmax to the step-wise interaction probability $p_k$.}
  \label{fig:phasehead}
  \vspace{-0.8em}
\end{figure}}{}

\paragraph{Phase-guided exploration.}
PPO~\cite{ppo} requires tractable action log-likelihoods over the $E$ executed actions in each chunk~\cite{reinflow}.
We sample each executed action $k\in\{1,\dots,E\}$ from a factorized Gaussian around the deterministic chunk prediction $\mu_\theta^k(o_t)\in\mathbb{R}^{d_a}$, $a_t^k\sim\mathcal N\big(\mu_\theta^k(o_t),\,\mathrm{diag}(\sigma_k^2)\big)$, replacing the final Euler step for flow-matching heads so perturbations act directly in action space, and sum log-likelihoods over $k=1,\dots,E$.
Whereas standard PPO shares a learnable per-dimension scale $\sigma_k=\sigma\in\mathbb{R}_+^{d_a}$ across all chunk steps, phase-guided exploration allocates variance via
\begin{equation}
  \sigma_k = \sigma \cdot g\big(p_k(o_t)\big), \qquad \mathbb{E}\big[g(p_k)^2\big] = 1,
  \label{eq:noise}
\end{equation}
where $g(p_k)$ increases monotonically with $p_k$ and is normalized once over chunk steps on training reset states (schedules detailed in the supplementary material).
\Cref{eq:noise} shifts exploration from predictable transit toward contact-rich interaction without inflating total perturbation energy, and reduces to uniform exploration whenever a chunk lies uniformly in interaction ($g(p_k)\approx 1$).

\begin{table*}[t]
\centering
\small
\setlength{\tabcolsep}{4.5pt}
\renewcommand{\arraystretch}{1.05}
\begin{tabular}{@{}l ccc cc cc >{\hspace{9pt}}c cc cc@{}}
\toprule
\multirow{3}{*}[-0.35em]{\hdr{Method}} & \multicolumn{7}{c}{\ILpill\;\; \hdr{Supervised fine-tuning} \;\sub{all 50 tasks}}
 & \multicolumn{5}{c}{\hspace{9pt}\RLpill\;\; \hdr{RL post-training} \;\sub{6 stress-test tasks$^\dagger$}} \\
\arrayrulecolor{rbTeal}\cmidrule[0.7pt](lr){2-8}\cmidrule[0.7pt](l{11pt}){9-13}\arrayrulecolor{black}
 & \multicolumn{3}{c}{Success rate (\%)\,\higherbetter}
 & \multicolumn{2}{c}{Budgeted success}
 & \multicolumn{2}{c}{Cost\,\lowerbetter}
 & \multicolumn{3}{c}{\hspace{9pt}Success rate (\%)\,\higherbetter}
 & \multicolumn{2}{c}{Cost\,\lowerbetter} \\
\cmidrule(lr){2-4}\cmidrule(lr){5-6}\cmidrule(lr){7-8}\cmidrule(l{11pt}r){9-11}\cmidrule(l){12-13}
 & Easy & Hard & Avg. & $F(100)$\,\higherbetter & $b_{80}$\,\lowerbetter & Steps & Calls
 & SFT & RL & $\Delta$ & Steps & Calls \\
\midrule
\mBase  & 83.4 & 82.5 & 83.0 & 15.8 & 435 & 263.9 & 17.0 & \best{84.8} & \best{94.0} & +9.3 & 162.4 & 10.5 \\
\mSpeed & 85.5 & \second{85.3} & \second{85.4} & \second{56.2} & \second{220} & \second{178.3} & \second{11.6} & 77.6 & 92.5 & \second{+14.9} & \second{102.1} & \second{6.7} \\
\mSkip  & \second{85.7} & 84.0 & 84.8 & 50.6 & 315 & 207.9 & 13.5 & \second{78.8} & 93.4 & +14.7 & 115.6 & 7.8 \\
\mTrim  & -- & -- & -- & -- & -- & -- & -- & \best{84.8} & \second{93.8} & +9.0 & 163.8 & 10.7 \\
\grouprule
\oursrow
\mOurs  & \best{87.6} & \best{87.6} & \best{87.6} & \best{67.1} & \best{190} & \best{159.0} & \best{10.3} & 74.9 & 92.6 & \best{+17.7} & \best{94.9} & \best{6.2} \\
\oursrow
\multicolumn{1}{@{}r}{\sub{vs.\ Baseline}} & \deltarow{+4.2} & \deltarow{+5.0} & \deltarow{+4.6} & \deltarow{4.2$\times$} & \deltarow{$-$56\%} & \deltarow{$-$40\%} & \deltarow{$-$39\%}
 & \sub{$-$9.8} & \sub{$-$1.4} & \deltarow{+8.4} & \deltarow{$-$42\%} & \deltarow{$-$41\%} \\
\bottomrule
\end{tabular}
\vspace{-0.4em}
\caption{\textbf{Results on RoboTwin~2.0.}
\emph{Left:} SFT across all 50 tasks, 10{,}000 episodes per method. Easy and Hard denote clean and domain-randomized evaluation. $F(100)$ is the percentage of episodes solved within 100 control steps and $b_{80}$ the smallest step budget solving 80\% of episodes (\cref{sec:measure}). Steps and policy calls average over all episodes, including failures.
\emph{Right:} RL post-training on six stress-test tasks$^\dagger$ leaving substantial room for improvement after SFT (\cref{sec:exp:setup}), 1{,}200 held-out episodes per method; SFT evaluates each initial checkpoint on this subset ($\Delta$ is computed before rounding). SFT baselines use standard PPO; \methodname uses phase-guided exploration (\cref{sec:method:rl}). Best in bold, second underlined.
$^\dagger$\,handover block, move can pot, move pillbottle pad, pick diverse bottles, pick dual bottles, stamp seal.
$^\ddagger$\,PolicyTrim post-trains Baseline SFT in the same PPO framework (selecting $E=16$ from $\{16,32,50\}$).}
\label{tab:robotwin}
\vspace{-0.6em}
\end{table*}

\section{Experiments}
\label{sec:exp}

We evaluate \methodname across SFT (\cref{sec:exp:main}) and RL post-training (\cref{sec:exp:rl}), analyze the respective roles of stride resampling, RL, and phase-guided exploration (\cref{sec:exp:pace,sec:exp:ablation}), and validate physical and real-robot execution speedups (\cref{sec:exp:time,sec:exp:real}).

\begin{figure*}[t]
  \centering
  \includegraphics[width=\textwidth]{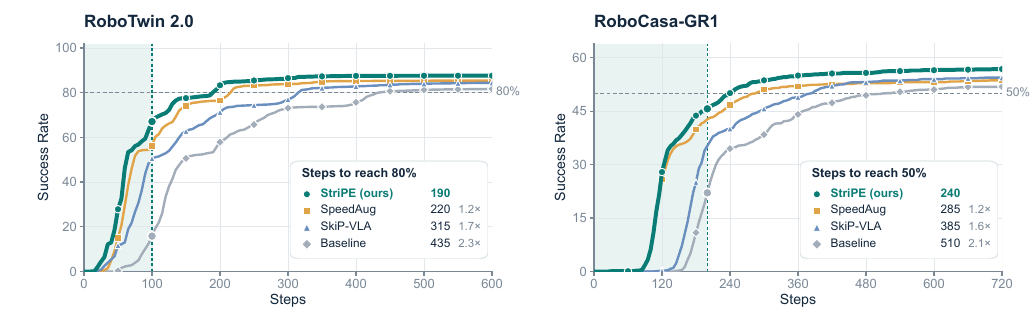}
  \vspace{-1.6em}
  \caption{\textbf{Budgeted success rate $F(b)$ after SFT.} Each curve plots the fraction of all evaluation episodes solved within a budget of $b$ control steps; failed episodes count as unsolved at every budget. The shaded band highlights tight step budgets. Insets report the iso-success budget $b_s$, the control steps required to solve 80\% (RoboTwin~2.0) or 50\% (RoboCasa-GR1) of episodes, and its ratio relative to \methodname.}
  \label{fig:budget}
  \vspace{-0.6em}
\end{figure*}

\subsection{Setup}
\label{sec:exp:setup}

\paragraph{Benchmarks.}
RoboTwin~2.0~\cite{robotwin2} comprises 50 bimanual manipulation tasks on an Aloha-AgileX platform, evaluated over 10{,}000 episodes per method across clean (Easy) and domain-randomized (Hard) scenes.
RoboCasa-GR1~\cite{robocasa,gr00t} comprises 24 tabletop tasks on a Fourier GR1 humanoid with bimanual dexterous hands, evaluated over 1{,}200 seeded episodes per method.
All training data splits, episode step limits, and evaluation protocols follow the official benchmark defaults.

\paragraph{Models.}
Because neither \methodname nor the resampling baselines modify the base VLA architecture or inference pipeline, all methods adopt the default model and training configurations of StarVLA~\cite{starvla} on each benchmark, built on Qwen3-VL-4B~\cite{qwen3vl}: a parallel regression head~\cite{openvlaoft} ($H=50$, $E=16$) on RoboTwin~2.0 and a flow-matching head~\cite{gr00t} ($S=4$ Euler steps, $H=16$, $E=12$) on RoboCasa-GR1.
Full training hyperparameters are provided in the supplementary material.

\paragraph{Baselines.}
We compare standard uniform SFT (Baseline), phase-agnostic speed augmentation (SpeedAug~\cite{speedaug}), and deterministic endpoint skipping adapted to the same VLA (SkiP-VLA~\cite{skip}); all share identical architectures, demonstrations, and SFT schedules, differing solely in demonstration resampling (\cref{tab:special}).
For RL post-training, the three SFT baselines use standard PPO, and we additionally compare against PolicyTrim~\cite{policytrim}, which post-trains the Baseline SFT policy with its two-stage window-extension and step-saving rewards within the same PPO framework.

\paragraph{RL protocol.}
To evaluate whether RL can elevate reliability on challenging tasks without sacrificing execution speed, we select a six-task stress-test subset on each benchmark: on RoboTwin~2.0, six tasks with the largest room for improvement after SFT (\cref{tab:robotwin}, right), and on RoboCasa-GR1, six tasks where all four SFT policies start within 4 points of each other (\cref{tab:gr1}, bottom).
All methods optimize a sparse binary success reward ($\gamma=0.99$) with PPO~\cite{ppo} for 200 updates on RoboTwin~2.0 and 150 updates on RoboCasa-GR1, using periodic online validation to select the checkpoint evaluated on 1{,}200 and 300 held-out episodes, respectively.

\paragraph{Metrics.}
\label{sec:measure}
We report task success rate (SR) alongside control steps and policy calls averaged over all evaluation episodes, including failures.
To jointly evaluate effectiveness and efficiency across step budgets in a single curve, we define the \emph{budgeted success rate} for policy $\pi$ over $N$ episodes,
\begin{equation}
  F_\pi(b) = \frac{1}{N}\sum_{i=1}^{N} \mathbf{1}\big[\,\text{episode } i \text{ succeeds and } T_i \le b\,\big],
  \label{eq:fb}
\end{equation}
where $T_i$ is the number of control steps until episode $i$ first succeeds, omitting the subscript $\pi$ when clear from context.
$F(b)$ converges to SR as $b$ grows and rises earlier for policies that solve tasks both reliably and rapidly.
We summarize each curve by its tight-budget value $F(b_0)$ and its iso-success budget $b_s=\min\{b : F(b)\ge s\}$, the smallest step budget solving a fraction $s$ of episodes.

\subsection{Supervised fine-tuning}
\label{sec:exp:main}

\begin{table}[t]
\centering
\small
\setlength{\tabcolsep}{3.9pt}
\renewcommand{\arraystretch}{1.12}
\begin{tabular}{@{}l ccccc@{}}
\toprule
\multicolumn{6}{@{}l}{\ILpill\;\; \hdr{Supervised fine-tuning}} \\
\softcmidrule{1-6}
Method & SR\,\higherbetter & $F(200)$\,\higherbetter & $b_{50}$\,\lowerbetter & Steps\,\lowerbetter & Calls\,\lowerbetter \\
\midrule
\mBase  & 51.9 & 22.1 & 510 & 477.7 & 40.0 \\
\mSpeed & 53.7 & \second{42.8} & \second{285} & \second{418.5} & \second{35.1} \\
\mSkip  & \second{54.4} & 35.2 & 385 & 448.1 & 37.6 \\
\grouprule
\oursrow
\mOurs  & \best{56.8} & \best{45.7} & \best{240} & \best{399.8} & \best{33.6} \\
\oursrow
\multicolumn{1}{@{}r}{\sub{vs.\ Baseline}} & \deltarow{+4.9} & \deltarow{2.1$\times$} & \deltarow{$-$53\%} & \deltarow{$-$16\%} & \deltarow{$-$16\%} \\
\midrule[0.8pt]
\multicolumn{6}{@{}l}{\RLpill\;\; \hdr{RL post-training}} \\
\softcmidrule{1-6}
Method & SFT & RL\,\higherbetter & $\Delta$\,\higherbetter & Steps\,\lowerbetter & Calls\,\lowerbetter \\
\midrule
\mBase  & \second{49.0} & 51.7 & +2.7 & 455.1 & 38.2 \\
\mSpeed & \second{49.0} & 49.0 & +0.0 & \second{440.4} & 36.9 \\
\mSkip  & 46.3 & 48.3 & +2.0 & 466.5 & 39.1 \\
\mTrim  & \second{49.0} & \second{52.3} & \second{+3.3} & 443.9 & \second{32.2} \\
\grouprule
\oursrow
\mOurs  & \best{50.0} & \best{62.0} & \best{+12.0} & \best{356.2} & \best{30.0} \\
\oursrow
\multicolumn{1}{@{}r}{\sub{vs.\ Baseline}} & \deltarow{+1.0} & \deltarow{+10.3} & \deltarow{+9.3} & \deltarow{$-$22\%} & \deltarow{$-$21\%} \\
\bottomrule
\end{tabular}
\vspace{-0.4em}
\caption{\textbf{Results on RoboCasa-GR1.} \emph{Top:} SFT across all 24 tasks; $F(200)$ is the percentage of episodes solved within 200 control steps and $b_{50}$ the smallest step budget solving half of the episodes. \emph{Bottom:} RL post-training on six tasks where all SFT policies start within 4 points of each other. SFT baselines use standard PPO; \methodname uses phase-guided exploration. Steps and calls average over all episodes.
$^\ddagger$\,PolicyTrim post-trains the Baseline SFT policy with its two-stage efficiency rewards in the same PPO framework, executing up to 14 actions per call.}
\label{tab:gr1}
\vspace{-0.8em}
\end{table}

\Cref{tab:robotwin,tab:gr1} present SFT results across all 50 RoboTwin~2.0 tasks and 24 RoboCasa-GR1 tasks.
\methodname simultaneously leads both benchmarks in success rate, reaching 87.6\% on RoboTwin~2.0 and 56.8\% on RoboCasa-GR1 (+4.6 and +4.9 points over Baseline), while requiring the fewest policy calls ($-$39\% and $-$16\%) and control steps.
These gains hold consistently across both clean and domain-randomized scenes and widen markedly under tight step budgets (\cref{fig:budget}): within 100 steps on RoboTwin~2.0, \methodname solves $4.2\times$ as many episodes as Baseline (67.1\% vs.\ 15.8\%) and reaches 80\% success in 190 steps rather than 435 ($-$56\%).

Because the three SFT baselines instantiate special cases of \cref{eq:stride} (\cref{tab:special}), these results also isolate both design axes of \methodname's stride resampling.
Deterministic skipping (SkiP-VLA) compresses transit without diversifying interaction speed, whereas global speed augmentation (SpeedAug) ignores phase boundaries and scales transit and interaction identically.
Coupling randomized transit skipping with mild interaction strides yields the highest success rate and the lowest action cost.

\subsection{RL post-training}
\label{sec:exp:rl}

\begin{figure*}[t]
  \centering
  \includegraphics[width=\textwidth]{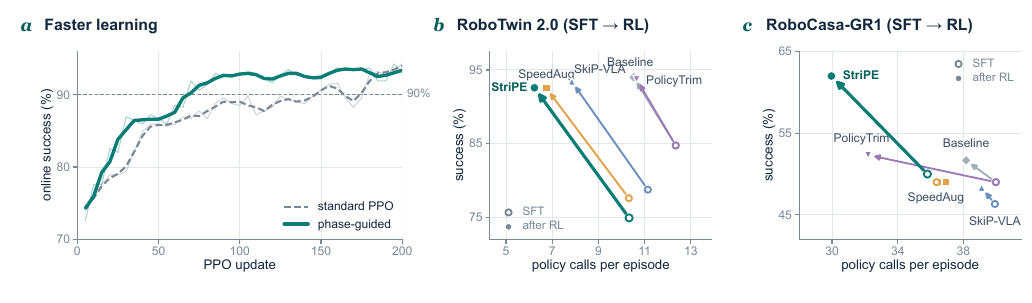}
  \vspace{-1.5em}
  \caption{\textbf{RL post-training.} \emph{(a)} Online validation success across six RoboTwin~2.0 stress-test tasks (384 episodes per point) from the same \methodname SFT checkpoint under standard PPO versus phase-guided exploration; markers denote the first update sustaining $\ge 90\%$ over three validations. \emph{(b, c)} SFT ($\circ$) to RL (filled) trajectories in the trade-off plane of policy calls versus held-out success; up and left is better (PolicyTrim starts from Baseline SFT).}
  \label{fig:rl}
  \vspace{-0.6em}
\end{figure*}

On the six RoboTwin~2.0 stress-test tasks, RL post-training lifts \methodname by +17.7 points from 74.9\% to 92.6\% SR, matching the high reliability of Baseline PPO and PolicyTrim while executing 42\% fewer control steps and 41\%--42\% fewer policy calls (\cref{tab:robotwin}, right).
On RoboCasa-GR1, where all SFT policies begin near 50\% SR, \methodname gains +12.0 points to reach 62.0\% (\cref{tab:gr1}, bottom), surpassing PolicyTrim by +9.7 points in success while using 20\% fewer control steps and 7\% fewer policy calls in a single PPO stage with a sparse binary reward.
In the plane of policy calls and task success (\cref{fig:rl}b,c), \methodname occupies the upper-left frontier on both benchmarks, showing that phase-coupled RL substantially boosts reliability without sacrificing execution speed.

\subsection{What drives the efficiency and reliability gains?}
\label{sec:exp:pace}

\begin{table}[t]
\centering
\small
\setlength{\tabcolsep}{4.6pt}
\renewcommand{\arraystretch}{1.08}
\begin{tabular}{@{}l cccc@{}}
\toprule
\multirow{2}{*}[-0.15em]{Training configuration} & \multirow{2}{*}[-0.15em]{SR\,\higherbetter} & \multicolumn{3}{c}{Per successful episode} \\
\arrayrulecolor{rbTeal}\cmidrule[0.7pt](l){3-5}\arrayrulecolor{black}
 & & Steps\,\lowerbetter & Steps/call & Calls\,\lowerbetter \\
\midrule
\multicolumn{5}{@{}l}{\hdr{RoboTwin~2.0}} \\
\mBase~SFT & 84.8 & 143.8 & 15.3 & 9.4 \\
\quad + standard PPO & \best{94.0} & 140.5 & 15.3 & 9.2 \\
\quad + PPO, step cost 0.5 & 93.9 & 140.8 & 15.2 & 9.2 \\
\quad + PolicyTrim & 93.8 & 140.6 & 15.2 & 9.2 \\
\oursrow
\textbf{\color{rbTealDark}\methodname SFT} & 74.9 & 67.9 & 14.9 & 4.6 \\
\oursrow
\quad + phase-guided PPO & 92.6 & \best{65.8} & 14.9 & \best{4.4} \\
\midrule
\multicolumn{5}{@{}l}{\hdr{RoboCasa-GR1}} \\
\mBase~SFT & 49.0 & 223.8 & 11.7 & 19.1 \\
\quad + standard PPO & 51.7 & 207.2 & 11.7 & 17.7 \\
\quad + PolicyTrim & 52.3 & 192.4 & 13.6 & 14.2 \\
\oursrow
\textbf{\color{rbTealDark}\methodname SFT} & 50.0 & 134.3 & 11.6 & 11.6 \\
\oursrow
\quad + phase-guided PPO & \best{62.0} & \best{133.2} & 11.5 & \best{11.5} \\
\bottomrule
\end{tabular}
\vspace{-0.4em}
\caption{\textbf{Disentangling execution speed, chunk window, and reliability.} Steps and calls are averaged over successful episodes, and steps/call is their aggregate ratio. Phase-aware SFT establishes faster execution speed (fewer steps); PPO elevates reliability at that speed, whereas PolicyTrim reduces calls mainly by executing longer windows per call. Bold marks the best value in each block.}
\label{tab:efficiency}
\vspace{-0.8em}
\end{table}

In successful rollouts, policy calls equal control steps divided by executed steps per call, separating physical execution speed (steps) from chunk utilization (steps/call).
\Cref{tab:efficiency} decomposes how SFT and RL shape these two factors alongside task success.

\paragraph{Standard PPO elevates reliability while preserving execution speed.}
Across the 991 RoboTwin~2.0 scenes solved by Baseline both before and after PPO, mean completion length remains virtually unchanged (142.6 to 142.3 steps), and faster SFT policies likewise maintain their episode lengths.
Even when adding an explicit step penalty $-c\,\Delta T/T_{\max}$ per chunk of $\Delta T$ steps ($c\in\{0.5,2.0\}$, budget $T_{\max}$), successful episode lengths stay nearly identical to sparse-reward PPO at matched updates and remain over twice as long as \methodname's SFT rollouts.

\paragraph{Window-extension RL saves calls via longer chunks.}
On RoboCasa-GR1, PolicyTrim lowers successful-episode calls by 20\% over standard PPO mainly by expanding steps per call from 11.7 to 13.6, while shortening physical steps by 7\%.
On RoboTwin~2.0, where extending beyond $E=16$ hurts bimanual precision so its horizon sweep retains $E=16$ (15.2 steps/call), its step-saving stage leaves successful steps (140.6) and calls (9.2) virtually identical to standard PPO (140.5, 9.2), over twice \methodname's step count (65.8, 4.4).

\paragraph{Phase-aware SFT sets execution speed and unlocks RL gains.}
At nearly identical steps per call, \methodname's SFT policy cuts successful-episode control steps by 53\% on RoboTwin~2.0 and 40\% on RoboCasa-GR1 relative to Baseline.
Moreover, compared with global speed scaling (SpeedAug) and deterministic single-step skipping (SkiP-VLA), which gain only 0.0 and +2.0 points from PPO on RoboCasa-GR1 (\cref{tab:gr1}), \methodname's smooth multi-speed supervision gains +8.7 points even under identical standard PPO and +12.0 points with phase-guided exploration (\cref{tab:ablation}).

\begin{takeaway}
\textbf{\color{rbTealDark}Takeaway.} Effectiveness and efficiency emerge from a clear two-stage division of labor: SFT sets the physical execution speed, whereas RL elevates reliability at that speed (or extends chunk windows under explicit horizon rewards). Coupling stride resampling in SFT with phase-guided exploration in RL advances both axes together.
\end{takeaway}

\subsection{Effect of phase-guided exploration}
\label{sec:exp:ablation}

\begin{table}[t]
\centering
\small
\setlength{\tabcolsep}{3.8pt}
\renewcommand{\arraystretch}{1.10}
\begin{tabular}{@{}l cccc@{}}
\toprule
Exploration on \methodname SFT & SR\,\higherbetter & $\Delta$\,\higherbetter & Steps\,\lowerbetter & Calls\,\lowerbetter \\
\midrule
\textcolor{rbMuted}{\emph{\methodname SFT, no RL}} & \textcolor{rbMuted}{50.0} & \textcolor{rbMuted}{--} & \textcolor{rbMuted}{427.1} & \textcolor{rbMuted}{35.8} \\
\grouprule
+ Standard PPO (Euler) & 58.7 & +8.7 & 380.5 & 32.0 \\
+ Standard PPO (Flow-SDE) & \second{59.3} & \second{+9.3} & \second{379.7} & \second{31.9} \\
\grouprule
\oursrow
\textbf{\color{rbTealDark}+ Phase-guided PPO (ours)} & \best{62.0} & \best{+12.0} & \best{356.2} & \best{30.0} \\
\bottomrule
\end{tabular}
\vspace{-0.4em}
\caption{\textbf{Exploration strategies on RoboCasa-GR1.} All RL runs start from the same \methodname SFT checkpoint and train for 150 PPO updates on the six-task subset (300 held-out episodes). Euler and Flow-SDE inject uniform noise across the chunk; \methodname allocates the calibrated variance budget across chunk steps via \cref{eq:noise}.}
\label{tab:ablation}
\vspace{-0.8em}
\end{table}

\begin{table}[t]
\centering
\small
\setlength{\tabcolsep}{3.0pt}
\renewcommand{\arraystretch}{1.07}
\begin{tabular}{@{}l ccc ccc@{}}
\toprule
\multicolumn{7}{@{}l}{\ILpill\;\; \hdr{Supervised fine-tuning} \;\sub{5 Dobot tasks, $\pi_{0.5}$}} \\
\softcmidrule{1-7}
 & \multicolumn{3}{c}{\mBase} & \multicolumn{3}{c}{\textbf{\color{rbTealDark}\methodname}} \\
\cmidrule(lr){2-4}\cmidrule(l){5-7}
Task & SR\,\higherbetter & Steps\,\lowerbetter & Calls\,\lowerbetter & SR\,\higherbetter & Steps\,\lowerbetter & Calls\,\lowerbetter \\
\midrule
Tidy desk     & 70.0 & 185.7 & 23.8 & \best{74.2} & \best{139.9} & \best{18.1} \\
Stack bowl    & \best{60.0} & 180.3 & 23.2 & 51.7 & \best{134.9} & \best{17.5} \\
Pick grape    & 90.3 &  96.1 & 12.6 & \best{93.3} &  \best{71.9} &  \best{9.5} \\
Push button   & 41.3 &  91.8 & 11.9 & \best{45.2} &  \best{50.9} &  \best{7.1} \\
Insert flower & \best{65.3} &  86.9 & 11.6 & 63.3 &  \best{62.3} &  \best{8.4} \\
\grouprule
\oursrow
\hdr{Average} & 65.4 & 128.2 & 16.6 & \best{65.5} & \best{92.0} & \best{12.1} \\
\oursrow
\multicolumn{1}{@{}r}{\sub{vs.\ Baseline}} & & & & \deltarow{+0.1} & \deltarow{$-$28\%} & \deltarow{$-$27\%} \\
\midrule[0.8pt]
\multicolumn{7}{@{}l}{\RLpill\;\; \hdr{RL post-training} \;\sub{real-world PPO}} \\
\softcmidrule{1-7}
 & \multicolumn{3}{c}{\mBase{} + PPO} & \multicolumn{3}{c}{\textbf{\color{rbTealDark}\methodname{} + Phase PPO}} \\
\cmidrule(lr){2-4}\cmidrule(l){5-7}
Task & SR\,\higherbetter & Steps\,\lowerbetter & Calls\,\lowerbetter & SR\,\higherbetter & Steps\,\lowerbetter & Calls\,\lowerbetter \\
\midrule
Tidy desk     & 80.0 & 192.3 & 24.6 & \best{88.9} & \best{145.3} & \best{18.8} \\
Stack bowl    & 73.3 & \best{203.1} & \best{26.1} & \best{93.3} & 206.5 & 26.5 \\
Pick grape    & 86.7 & 114.2 & 14.9 & \best{100.0} &  \best{89.8} & \best{11.9} \\
Push button   & 52.6 &  88.9 & 11.8 & \best{55.0} &  \best{64.1} &  \best{8.7} \\
Insert flower & 70.0 & 159.6 & 20.5 & \best{85.0} &  \best{68.8} &  \best{9.0} \\
\grouprule
\oursrow
\hdr{Average} & 72.5 & 151.6 & 19.6 & \best{84.4} & \best{114.9} & \best{15.0} \\
\oursrow
\multicolumn{1}{@{}r}{\sub{vs.\ Baseline}} & & & & \deltarow{+11.9} & \deltarow{$-$24\%} & \deltarow{$-$23\%} \\
\bottomrule
\end{tabular}
\vspace{-0.4em}
\caption{\textbf{Real-robot manipulation with $\pi_{0.5}$ on five Dobot tasks.} Success rate (SR, \%) alongside executed control steps and policy calls at $E=8$ actions per call over successful rollouts.}
\label{tab:real}
\vspace{-0.8em}
\end{table}

Starting from the same \methodname SFT checkpoint, phase-guided exploration improves both RL convergence speed and final success over uniform exploration.
On RoboTwin~2.0 (\cref{fig:rl}a), it sustains $\ge 90\%$ online success from update 70 versus 150 for standard PPO ($2.1\times$ faster), lifts mean online success from 87.2\% to 89.8\%, and reaches 92.6\% held-out SR at 6.2 calls.
On RoboCasa-GR1 (\cref{tab:ablation}), uniform Euler and Flow-SDE PPO reach 58.7\% and 59.3\% SR; reallocating the calibrated budget via \cref{eq:noise} reaches 62.0\% (+3.3 and +2.7 points) with the fewest steps (356.2) and calls (30.0).

\subsection{Physical execution time}
\label{sec:exp:time}

To verify that fewer control steps translate into shorter physical execution, we measure simulated physical duration (physics substeps times simulation timestep, excluding reset and inference) over 120 rollouts per SFT policy across the six RoboTwin~2.0 tasks.
Successful episodes take 45.0\,s for Baseline, 30.9\,s for SpeedAug, and 25.4\,s for \methodname ($-$44\%), confirming faster physical execution; cutting 4B-VLA calls by roughly 40\% widens end-to-end wall-clock speedup further.

\subsection{Real-robot experiments}
\label{sec:exp:real}

To validate physical deployment, we fine-tune $\pi_{0.5}$~\cite{pi05} with $H=50$ and $E=8$ at 30\,Hz on five single-arm tasks on a Dobot X-Trainer: tidying a desk, stacking bowls, picking a grape, pressing a button, and inserting a flower (\cref{tab:real}).
After 3{,}000 SFT updates, we collect online rollouts to post-train Baseline and \methodname via real-world PPO, modulating final-step Flow-SDE noise with our frozen phase head for \methodname, and evaluate on held-out trials.
Because shared-server inference and network jitter add non-policy variance to wall-clock time, we report executed steps and policy calls on successful rollouts, with videos and timing logs in the supplementary material.

After SFT, \methodname matches Baseline in average success rate while cutting steps by 28\% and calls by 27\% across all five tasks.
Real-world RL further raises \methodname to 84.4\% average success versus 72.5\% for Baseline PPO, a +11.9-point gain that wins every task and reaches 100.0\% on grape picking and 93.3\% on bowl stacking.
Meanwhile, \methodname uses 24\% fewer steps and 23\% fewer calls overall, halving flower-insertion calls from 20.5 to 9.0, while comparable bowl-stacking steps reflect closed-loop re-grasping recoveries where Baseline fails.

\section{Conclusion}
\label{sec:conclusion}

We presented \textbf{\methodname}, a phase-aware two-stage training framework for effective and efficient VLA manipulation.
By coupling SFT and RL through a shared decomposition of trajectories into free-space transit and contact-rich interaction phases, \methodname skips rapidly across predictable transit while preserving dense control in interaction phases during SFT, and uses a lightweight phase head to focus RL exploration on contact-critical steps without deployment overhead.
Our experiments across 74 simulation tasks and real-robot deployment show that SFT sets physical execution speed while RL elevates reliability at that speed, enabling \methodname to achieve higher success rates with substantially fewer control steps, policy calls, and shorter execution time.

\section*{LLM Usage Statement}
Cursor was used as an AI-assisted writing tool for grammar checking and language polishing of author-drafted text across the manuscript. All research ideas, method designs, experimental implementations, and analyses were conceived and verified by the authors, who take full responsibility for the contents of this paper.

{
    \small
    \bibliographystyle{ieeenat_fullname}
    \bibliography{main,refs_rubato}
}

\clearpage
\appendix

\renewcommand{\thefigure}{S\arabic{figure}}
\renewcommand{\thetable}{S\arabic{table}}
\setcounter{figure}{0}
\setcounter{table}{0}

\renewcommand{\topfraction}{0.95}
\renewcommand{\dbltopfraction}{0.95}
\renewcommand{\bottomfraction}{0.95}
\renewcommand{\textfraction}{0.04}
\renewcommand{\floatpagefraction}{0.85}
\renewcommand{\dblfloatpagefraction}{0.85}

\makeatletter
\renewcommand{\paragraph}{\@startsection{paragraph}{4}{\z@}{1.15ex \@plus 0.3ex \@minus 0.15ex}{-0.8em}{\normalfont\normalsize\bfseries}}
\newcommand{\suppinlinefloats}{%
  \renewenvironment{table*}[1][]{\par\centering\def\@captype{table}}{\par\vspace{0.45em}}%
  \renewenvironment{figure*}[1][]{\par\centering\def\@captype{figure}}{\par\vspace{0.45em}}%
}
\makeatother

\twocolumn[{
  \suppinlinefloats
  \centering
  {\Large\textbf{\thetitle}\\}
  \vspace{0.15em}
  {\Large Supplementary Material\\}
  \vspace{0.35em}
\begin{table*}[t]
\centering
\footnotesize
\setlength{\tabcolsep}{5.5pt}
\renewcommand{\arraystretch}{1.00}
\begin{tabular}{@{}l lll@{}}
\toprule
\hdr{Configuration} & \hdr{RoboTwin~2.0} & \hdr{RoboCasa-GR1} & \hdr{Dobot X-Trainer (Real-Robot)} \\
\arrayrulecolor{rbTeal}\cmidrule[0.7pt](r){1-1}\cmidrule[0.7pt](lr){2-2}\cmidrule[0.7pt](lr){3-3}\cmidrule[0.7pt](l){4-4}\arrayrulecolor{black}
\multicolumn{4}{@{}l}{\ILpill\;\; \hdr{Platform, Architecture \& Supervised Fine-Tuning}} \\
\midrule
Robot embodiment & Bimanual Aloha-AgileX ($d_a=14$) & Fourier GR1 humanoid ($d_a=29$) & Single-arm Dobot X-Trainer ($d_a=7$) \\
Camera observations & Head + L/R wrist ($3\times 224^2$) & Egocentric head ($1\times 224^2$) & Side + R wrist ($2\times 224^2$) \\
Base VLA backbone & StarVLA (Qwen3-VL-4B, BF16) & StarVLA (Qwen3-VL-4B, BF16) & OpenPI $\pi_{0.5}$ (3.35B, BF16) \\
Action head & Parallel L1 regression & Flow-matching DiT ($S=4$ Euler) & Flow-matching expert ($S=10$ Euler) \\
Chunk \& execution $(H, E)$ & $H=50,\; E=16$ & $H=16,\; E=12$ & $H=50,\; E=8$ \\
Tasks \& demonstrations & 50 tasks, 27{,}500 trajectories & 24 tasks, 24{,}000 trajectories & 5 tasks, 424 trajectories \\
Optimizer \& learning rate & AdamW ($10^{-4}$ head, $10^{-5}$ VLM) & AdamW ($10^{-4}$ head, $3\times 10^{-5}$ VLM) & AdamW ($2.5\times 10^{-5}$, EMA $0.99$) \\
Batch size \& SFT updates & $32 \times 150{,}000$ & $192 \times 30{,}000$ & $64 \times 3{,}000$ \\
Max interaction speedup & $1+\alpha = 3\times$ ($\alpha=2$) & $1+\alpha = 3\times$ ($\alpha=2$) & $1+\alpha = 3\times$ ($\alpha=2$) \\
\midrule[0.7pt]
\multicolumn{4}{@{}l}{\hdr{Offline Phase Decomposition \& Phase Head $h_\psi$ (frozen VLA backbone)}} \\
\midrule
Offline phase labels & Default MSK settings~\cite{skip} & Default MSK settings~\cite{skip} & Default MSK settings~\cite{skip} \\
Phase head size \& loss & 2.61M, masked BCE & 1.73M, masked BCE & 1.59M, masked BCE \\
\midrule[0.7pt]
\multicolumn{4}{@{}l}{\RLpill\;\; \hdr{RL Post-Training (PPO)}} \\
\midrule
Reward \& $(\gamma, \lambda_{\mathrm{GAE}})$ & Sparse binary $\{0,1\}$, $(0.99, 0.95)$ & Sparse binary $\{0,1\}$, $(0.99, 0.95)$ & Sparse binary $\{0,1\}$, $(0.99, 0.95)$ \\
PPO clip $\epsilon$ \& actor LR & $\epsilon=0.2$, $1\times 10^{-6}$ & $\epsilon=0.2$, $1\times 10^{-6}$ & $\epsilon=0.2$, $1\times 10^{-6}$ \\
RL training budget & 200 updates (384 ep / update) & 150 updates (192 ep / update) & Online physical rollouts \\
Evaluation episodes & 1{,}200 episodes (6 tasks $\times$ 200) & 300 episodes (6 tasks $\times$ 50) & Physical evaluation trials (5 tasks) \\
\bottomrule
\end{tabular}
\vspace{-0.3em}
\caption{\textbf{Shared model and training configurations across platforms.} Within each benchmark, all compared SFT methods (Baseline, SpeedAug, SkiP-VLA, and \methodname) follow the default backbone and training settings, differing solely in query-index resampling. All RL runs within each platform share identical PPO hyperparameters, sparse binary rewards, and evaluation protocols.}
\label{tab:supp:hyperparams}
\end{table*}

}]

This supplementary material details our training configurations (\cref{sec:supp:configs}), qualitative and physical-time analyses (\cref{sec:supp:analysis}), real-robot setup and rollouts (\cref{sec:supp:real}), per-task simulation results (\cref{sec:supp:pertask}), and future directions (\cref{sec:supp:limitations}).

\section{Shared Architectures and Training Configurations}
\label{sec:supp:configs}

\begin{table}[t!]
\centering
\footnotesize
\setlength{\tabcolsep}{7.5pt}
\renewcommand{\arraystretch}{1.08}
\begin{tabular}{@{}l ccc@{}}
\toprule
Platform ($E$) & Params & Val.\ Acc.\,(\%)\,\higherbetter & Val.\ BCE\,\lowerbetter \\
\midrule
RoboTwin~2.0 ($16$)   & 2.61M & 89.1 & 0.315 \\
RoboCasa-GR1 ($12$)   & 1.73M & 82.8 & 0.392 \\
Dobot X-Trainer ($8$) & 1.59M & 88.1 & 0.270 \\
\bottomrule
\end{tabular}
\vspace{-0.3em}
\caption{\textbf{Validation performance of the frozen-backbone phase head $h_\psi$.} Step-wise classification accuracy (at threshold $0.5$) and binary cross-entropy (BCE) loss over executed steps $k\in\{1,\dots,E\}$ on the validation set across all three platforms.}
\label{tab:supp:phasehead}
\end{table}

\paragraph{Uniform SFT and RL configurations.}
\Cref{tab:supp:hyperparams} summarizes the SFT and RL settings across RoboTwin~2.0~\cite{robotwin2}, RoboCasa-GR1~\cite{robocasa,gr00t}, and the Dobot X-Trainer platform.
Within each platform, Baseline, SpeedAug~\cite{speedaug}, SkiP-VLA~\cite{skip}, and \methodname share the exact same model architecture, training dataset and configuration, differing solely in how SFT query indices $q_1,\dots,q_H$ are sampled (\cref{tab:special}).
At evaluation and deployment, the phase head $h_\psi$ is discarded and all policies run with identical inference cost.

\paragraph{Offline phase decomposition and phase head.}
Demonstrations are segmented offline into transit ($y_\tau=0$) and interaction ($y_\tau=1$) phases using the default Motion Spectrum Keying (MSK) settings from SkiP~\cite{skip} without per-task tuning.
Trained behind a stop-gradient on frozen VLA features using binary cross-entropy over non-boundary resampled steps (\cref{sec:method:rl}), $h_\psi$ reaches $82.8\%$--$89.1\%$ step-wise accuracy (threshold $0.5$) and $0.270$--$0.392$ validation BCE across the three platforms (\cref{tab:supp:phasehead}).

\paragraph{Phase-guided exploration.}
During RL post-training (\cref{sec:method:rl}), standard PPO and phase-guided PPO follow the same optimization schedule and sparse binary reward (\cref{tab:supp:hyperparams}).
From frozen predictions $p_k(o_t)\in(0,1)$ over executed steps $k\in\{1,\dots,E\}$, monotonic weights $\tilde g(p_k)$ are normalized once on reset observations via $g(p_k) = \tilde g(p_k) / \sqrt{\mathbb{E}[\tilde g(p_k)^2]}$, preserving $\mathbb{E}[g(p_k)^2]=1$ while concentrating exploration on contact-rich steps.

\paragraph{PolicyTrim baseline.}
Following PolicyTrim~\cite{policytrim}, we initialize from Baseline SFT and evaluate $M=3$ candidate horizons from $E$ to $H$ ($\{16, 32, 50\}$ on RoboTwin~2.0, $E^*=16$; $\{12, 14, 16\}$ on RoboCasa-GR1, $E^*=14$; $G=8$), followed by its step-saving PPO stage (\cref{tab:supp:hyperparams}).

\twocolumn[{
  \suppinlinefloats
  \begin{figure*}[t]
    \centering
    \includegraphics[width=0.91\textwidth]{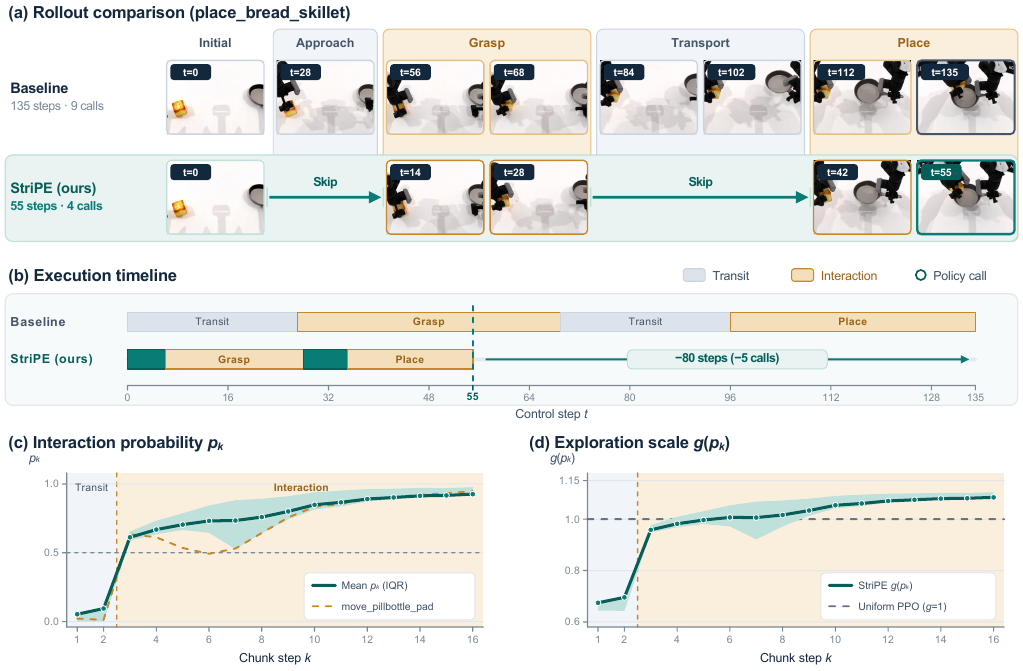}
    \vspace{-0.95em}
    \caption{\textbf{Phase-aware execution and exploration in simulation.} \emph{(a)} From the same initial scene on RoboTwin~2.0 (\texttt{place\_bread\_skillet}, $H=50,\; E=16$), Baseline steps densely throughout transit and contact (8 frames, 135 steps, 9 calls), whereas \methodname skips across transit and retains dense closed-loop control during grasp and placement (5 frames, 55 steps, 4 calls). \emph{(b)} Execution timeline on a shared control-step axis. \emph{(c, d)} Frozen phase-head interaction probabilities $p_k(o_t)$ across the six RoboTwin~2.0 RL tasks (mean and IQR) and exploration scale $g(p_k)$ ($\mathbb{E}[g(p_k)^2]=1$).}
    \label{fig:supp:sim}
  \end{figure*}
  \vspace{-0.3em}
  {\def\suppSkipPhysTime{1}
\unless\ifdefined\suppSkipStepCost
\begin{table*}[t]
\centering
\footnotesize
\setlength{\tabcolsep}{6.2pt}
\renewcommand{\arraystretch}{0.98}
\begin{tabular}{@{}l c cc ccc@{}}
\toprule
\multirow{2}{*}[-0.15em]{\hdr{Training configuration}} & \multirow{2}{*}[-0.15em]{SR\,(\%)\,\higherbetter} & \multicolumn{2}{c}{All episodes} & \multicolumn{3}{c}{Successful episodes} \\
\cmidrule(lr){3-4}\cmidrule(l){5-7}
 & & Steps\,\lowerbetter & Calls\,\lowerbetter & Steps\,\lowerbetter & Steps/call & Calls\,\lowerbetter \\
\midrule
\mBase{} SFT \sub{(no RL)} & \textcolor{rbMuted}{84.8} & \textcolor{rbMuted}{191.8} & \textcolor{rbMuted}{12.3} & \textcolor{rbMuted}{143.8} & \textcolor{rbMuted}{15.3} & \textcolor{rbMuted}{9.4} \\
\quad + standard PPO ($c=0$) & \best{94.0} & 162.4 & 10.5 & 140.5 & 15.3 & 9.2 \\
\quad + step-penalty PPO ($c=0.5$) & 93.9 & 163.2 & 10.6 & 140.8 & 15.2 & 9.2 \\
\quad + PolicyTrim~\cite{policytrim} & 93.8 & 163.8 & 10.7 & 140.6 & 15.2 & 9.2 \\
\mSpeed{} + standard PPO ($c=0$) & 92.5 & 102.1 & 6.7 & 70.4 & 14.7 & 4.8 \\
\oursrow
\textbf{\color{rbTealDark}\methodname{} SFT} \sub{(no RL)} & \textcolor{rbMuted}{74.9} & \textcolor{rbMuted}{161.5} & \textcolor{rbMuted}{10.3} & \textcolor{rbMuted}{67.9} & \textcolor{rbMuted}{14.9} & \textcolor{rbMuted}{4.6} \\
\oursrow
\textbf{\color{rbTealDark}\quad + phase-guided PPO (ours)} & 92.6 & \best{94.9} & \best{6.2} & \best{65.8} & 14.9 & \best{4.4} \\
\bottomrule
\end{tabular}
\vspace{-0.3em}
\caption{\textbf{Step-penalty PPO and episode-length decomposition on RoboTwin~2.0.} Evaluated over 1{,}200 episodes across the six RoboTwin~2.0 RL tasks (200 PPO updates), complementing \cref{tab:efficiency}. Adding an explicit per-chunk step penalty $-c\,\Delta T / T_{\max}$ ($c=0.5$) leaves Baseline's successful completion length virtually unchanged (140.8 vs.\ 140.5 steps), remaining over $2.1\times$ longer than \methodname (65.8 steps).}
\label{tab:supp:stepcost}
\end{table*}
\fi

\unless\ifdefined\suppSkipPhysTime
\begin{table*}[t]
\centering
\footnotesize
\setlength{\tabcolsep}{5.0pt}
\renewcommand{\arraystretch}{1.05}
\begin{tabular}{@{}l ccc ccc ccc c@{}}
\toprule
 & \multicolumn{3}{c}{\mBase} & \multicolumn{3}{c}{\mSpeed} & \multicolumn{3}{c}{\mOurs} & \multirow{2}{*}[-0.15em]{\makecell{Time $\Delta$\\vs.\ Base}} \\
\cmidrule(lr){2-4}\cmidrule(lr){5-7}\cmidrule(lr){8-10}
\hdr{Task} & Steps\,\lowerbetter & Calls\,\lowerbetter & Time\,(s)\,\lowerbetter & Steps\,\lowerbetter & Calls\,\lowerbetter & Time\,(s)\,\lowerbetter & Steps\,\lowerbetter & Calls\,\lowerbetter & Time\,(s)\,\lowerbetter & \\
\midrule
Handover block & 252.1 & 16.0 & 75.7 & \second{136.3} & \second{9.1} & \second{54.0} & \best{124.6} & \best{7.9} & \best{44.4} & \deltarow{$-$41\%} \\
Move can pot & 130.6 & 8.7 & 42.6 & \second{66.1} & \second{4.6} & \second{28.8} & \best{57.1} & \best{3.9} & \best{21.5} & \deltarow{$-$49\%} \\
Move pillbottle pad & 126.2 & 8.5 & 40.8 & \second{64.5} & \second{4.4} & \second{28.0} & \best{59.2} & \best{4.0} & \best{22.0} & \deltarow{$-$46\%} \\
Pick diverse bottles & 99.3 & 6.6 & 33.6 & \second{53.2} & \second{3.8} & \second{24.9} & \best{44.0} & \best{3.0} & \best{17.4} & \deltarow{$-$48\%} \\
Pick dual bottles & 103.2 & 6.9 & 35.1 & \second{49.0} & \second{3.5} & \second{24.3} & \best{44.4} & \best{3.0} & \best{18.0} & \deltarow{$-$49\%} \\
Stamp seal & 127.6 & 8.3 & 37.5 & \second{65.9} & \second{4.5} & \second{26.3} & \best{57.7} & \best{4.0} & \best{19.4} & \deltarow{$-$48\%} \\
\grouprule
\oursrow
\hdr{Pooled successful rollouts} & 143.1 & 9.4 & 45.0 & \second{72.2} & \second{5.0} & \second{30.9} & \best{69.4} & \best{4.6} & \best{25.4} & \deltarow{$-$44\%} \\
Matched triplet-solved scenes \sub{($n=70$)} & 147.6 & -- & 46.2 & \second{75.6} & -- & \second{31.9} & \best{68.1} & -- & \best{24.8} & \deltarow{$-$46\%} \\
\bottomrule
\end{tabular}
\vspace{-0.3em}
\caption{\textbf{Per-task simulated physical execution duration on RoboTwin~2.0.} Simulated physical time accumulates SAPIEN physics substeps ($\Delta t=4$\,ms per substep) over 120 rollouts per SFT policy (20 per task), excluding scene reset and VLA inference latency (\cref{sec:exp:time}). \methodname shortens physical execution by 41\%--49\% across every task (45.0\,s $\to$ 25.4\,s pooled, $-$44\%) and finishes faster than Baseline on all 70/70 scenes solved by all three policies (46.2\,s $\to$ 24.8\,s, $-$46\%), confirming consistent speedups on identical scenes.}
\label{tab:supp:phystime}
\end{table*}
\fi
}
}]

\section{Qualitative and Efficiency Analyses}
\label{sec:supp:analysis}

\paragraph{Phase-aware compression and exploration.}
In \cref{fig:supp:sim}a,b, uniform SFT expends dense steps throughout free-space approach and transport (135 steps, 9 calls), whereas \methodname skips across predictable transit and retains fine control during grasp and placement to finish at $t=55$ (4 calls).
In \cref{fig:supp:sim}c,d, predicted interaction probability $p_k(o_t)$ rises sharply after the initial transit steps ($k=1,2$), shifting $g(p_k)$ from $\approx 0.67$ in transit to $\approx 1.09$ during contact while preserving $\mathbb{E}[g(p_k)^2]=1$.

\paragraph{Step-penalty RL and physical execution time.}
Complementing \cref{sec:exp:pace,sec:exp:time}, \cref{tab:supp:stepcost} shows that adding an explicit step penalty during PPO leaves Baseline's successful episode length unchanged across the six RoboTwin~2.0 RL tasks ($140.8$ vs.\ $140.5$ steps, over $2.1\times$ \methodname's $65.8$ steps), as fixed-stride RL cannot recover transit skipping after uniform SFT.
In \cref{tab:supp:phystime}, simulated physical durations confirm shorter motion time on every task ($45.0$\,s for Baseline vs.\ $30.9$\,s for SpeedAug and $25.4$\,s for \methodname, faster on all 70/70 matched scenes).

\twocolumn[{
  \suppinlinefloats
  {\def\suppSkipStepCost{1}}
  {\def\suppSkipRealTiming{1}
\unless\ifdefined\suppSkipRealSpecs
\begin{table*}[t]
\centering
\footnotesize
\setlength{\tabcolsep}{4.8pt}
\renewcommand{\arraystretch}{1.08}
\begin{tabular}{@{}l c >{\raggedright\arraybackslash}p{4.9cm} >{\raggedright\arraybackslash}p{8.2cm}@{}}
\toprule
\hdr{Task} & \hdr{Demos} & \hdr{Language instruction} & \hdr{Physical setup \& binary success criterion} \\
\tealcmidrule{1-4}
Tidy desk & 100 & \texttt{tidy the desk} & Grasp both the sponge block and grape cluster from the tabletop and place both inside the bowl. \\
Stack bowl & 101 & \texttt{stack the bowl on the plate and pick the cube into the bowl} & Stack the bowl stably onto the target plate, then grasp the foam cube and place it inside the stacked bowl. \\
Pick grape & 63 & \texttt{put the grapes into the green plate} & Grasp the grape cluster cleanly by its stem without slipping and transfer it onto the green plate. \\
Push button & 60 & \texttt{push the button} & Align above the dome switch and depress the center button cleanly until full mechanical actuation. \\
Insert flower & 100 & \texttt{pick up the flower and insert it into the box} & Grasp the carnation stem from the table, lift upright, and insert it stably into the container slot. \\
\grouprule
\hdr{Total (5 tasks)} & \hdr{424} & & \\
\bottomrule
\end{tabular}
\vspace{-0.3em}
\caption{\textbf{Real-robot task specifications on the Dobot X-Trainer platform.} All four physical policies ($\pi_{0.5}$ SFT and RL for Baseline and \methodname) share the same 424 demonstrations, camera viewpoints ($2\times 224^2$), 30\,Hz joint-space controller ($H=50,\; E=8$), and binary completion criteria.}
\label{tab:supp:real_specs}
\end{table*}
\fi

\unless\ifdefined\suppSkipRealTiming
\begin{table*}[t]
\centering
\footnotesize
\setlength{\tabcolsep}{6.8pt}
\renewcommand{\arraystretch}{1.06}
\begin{tabular}{@{}l cccc cccc@{}}
\toprule
\multicolumn{9}{@{}l}{\ILpill\;\; \hdr{Supervised fine-tuning}} \\
\softcmidrule{1-9}
 & \multicolumn{4}{c}{\mBase} & \multicolumn{4}{c}{\mOurs} \\
\cmidrule(lr){2-5}\cmidrule(l){6-9}
\hdr{Task} & SR\,(\%)\,\higherbetter & Steps\,\lowerbetter & Calls\,\lowerbetter & Time\,(s)\,\lowerbetter & SR\,(\%)\,\higherbetter & Steps\,\lowerbetter & Calls\,\lowerbetter & Time\,(s)\,\lowerbetter \\
\midrule
Tidy desk & 70.0 & 185.7 & 23.8 & 31.3 & \best{74.2} & \best{139.9} & \best{18.1} & \best{30.2} \\
Stack bowl & \best{60.0} & 180.3 & 23.2 & 31.9 & 51.7 & \best{134.9} & \best{17.5} & \best{25.7} \\
Pick grape & 90.3 & 96.1 & 12.6 & 13.4 & \best{93.3} & \best{71.9} & \best{9.5} & \best{11.2} \\
Push button & 41.3 & 91.8 & 11.9 & 9.0 & \best{45.2} & \best{50.9} & \best{7.1} & \best{6.8} \\
Insert flower & \best{65.3} & 86.9 & 11.6 & 14.5 & 63.3 & \best{62.3} & \best{8.4} & \best{10.9} \\
\grouprule
\oursrow
\hdr{Average} & 65.4 & 128.2 & 16.6 & 20.0 & \best{65.5} & \best{92.0} & \best{12.1} & \best{17.0} \\
\oursrow
\multicolumn{1}{@{}r}{\sub{vs.\ Baseline}} & & & & & \deltarow{+0.1} & \deltarow{$-$28\%} & \deltarow{$-$27\%} & \deltarow{$-$15\%} \\
\midrule[0.8pt]
\multicolumn{9}{@{}l}{\RLpill\;\; \hdr{Real-world RL post-training}} \\
\softcmidrule{1-9}
 & \multicolumn{4}{c}{\mBase{} + PPO} & \multicolumn{4}{c}{\textbf{\color{rbTealDark}\methodname{} + Phase PPO (ours)}} \\
\cmidrule(lr){2-5}\cmidrule(l){6-9}
\hdr{Task} & SR\,(\%)\,\higherbetter & Steps\,\lowerbetter & Calls\,\lowerbetter & Time\,(s)\,\lowerbetter & SR\,(\%)\,\higherbetter & Steps\,\lowerbetter & Calls\,\lowerbetter & Time\,(s)\,\lowerbetter \\
\midrule
Tidy desk & 80.0 & 192.3 & 24.6 & 30.0 & \best{88.9} & \best{145.3} & \best{18.8} & \best{25.1} \\
Stack bowl & 73.3 & \best{203.1} & \best{26.1} & \best{29.4} & \best{93.3} & 206.5 & 26.5 & 35.3 \\
Pick grape & 86.7 & 114.2 & 14.9 & 17.2 & \best{100.0} & \best{89.8} & \best{11.9} & \best{12.3} \\
Push button & 52.6 & 88.9 & 11.8 & 7.7 & \best{55.0} & \best{64.1} & \best{8.7} & \best{6.5} \\
Insert flower & 70.0 & 159.6 & 20.5 & 21.4 & \best{85.0} & \best{68.8} & \best{9.0} & \best{12.2} \\
\grouprule
\oursrow
\hdr{Average} & 72.5 & 151.6 & 19.6 & 21.1 & \best{84.4} & \best{114.9} & \best{15.0} & \best{18.3} \\
\oursrow
\multicolumn{1}{@{}r}{\sub{vs.\ Baseline + PPO}} & & & & & \deltarow{+11.9} & \deltarow{$-$24\%} & \deltarow{$-$23\%} & \deltarow{$-$14\%} \\
\bottomrule
\end{tabular}
\vspace{-0.3em}
\caption{\textbf{Real-robot execution efficiency and wall-clock duration across five Dobot tasks.} Evaluated across SFT (300-step horizon) and online RL (450-step horizon) at $E=8$ actions per call (30\,Hz), complementing \cref{tab:real}. Success rate (SR, \%), mean executed steps, and mean policy calls over successful rollouts match \cref{tab:real}; Time (s) reports per-task median active duration from the first control step to final action completion (excluding resets and labeling). Per-call model forward time on the RTX 5880 Ada server is identical ($124.1$\,ms vs.\ $124.5$\,ms).}
\label{tab:supp:real_timing}
\end{table*}
\fi
}
}]

\section{Real-Robot Setup, Timing, and Rollouts}
\label{sec:supp:real}

\paragraph{Hardware setup and tasks.}
Physical experiments use a single-arm Dobot X-Trainer controlled at 30\,Hz in joint space (6-DoF relative joint deltas and a 1-DoF gripper command, $d_a=7$).
A fixed third-person side camera and a wrist-mounted camera stream $640\times 480$ RGB images at 30\,fps, resized to $224\times 224$ as inputs to $\pi_{0.5}$~\cite{pi05} ($H=50,\; E=8$).
All methods are trained on the same 424 demonstrations across five tabletop tasks, whose instructions and completion criteria are listed in \cref{tab:supp:real_specs}.

\newpage

\paragraph{Policy server and timing protocol.}
During both SFT evaluation (300-step horizon) and online RL post-training (450-step horizon), policy inference runs on a local RTX 5880 Ada server queried before each $E=8$-step chunk.
Because the phase head is discarded at deployment, per-call model forward latency is identical for Baseline and \methodname ($124.1$\,ms vs.\ $124.5$\,ms; $\approx 155$\,ms total server query time).
To separate robot execution from occasional shared-server or network latency spikes, \cref{tab:supp:real_timing} reports per-task median active episode duration alongside the mean steps and policy calls of \cref{tab:real}.

\twocolumn[{
  \suppinlinefloats
  {\def\suppSkipRealSpecs{1}}
}]

\paragraph{SFT and RL execution efficiency.}
Across both training stages in \cref{tab:supp:real_timing}, \methodname reduces executed steps by 24\%--28\%, policy calls by 23\%--27\%, and active completion time by 14\%--15\% on average while achieving the highest RL success rate on every task ($84.4\%$ vs.\ $72.5\%$ average SR).
Gains are largest on multi-stage transport tasks such as \emph{Insert flower} ($159.6 \to 68.8$ RL steps, $21.4\,\text{s} \to 12.2\,\text{s}$) and \emph{Tidy desk} ($192.3 \to 145.3$ steps, $30.0\,\text{s} \to 25.1\,\text{s}$).
On \emph{Stack bowl}, the higher RL steps and policy calls ($206.5$ and $26.5$) come from several trials in which the policy performs multiple failure-recovery attempts before completing the task ($93.3\%$ vs.\ $73.3\%$ SR).
Across single-pass completions without re-grasping, \methodname{} + Phase PPO averages $162.3$ steps and $20.9$ policy calls (vs.\ $199.5$ steps and $25.7$ calls for Baseline + PPO).

\newpage

\begin{figure*}[p]
  \centering
  \includegraphics[width=0.92\textwidth]{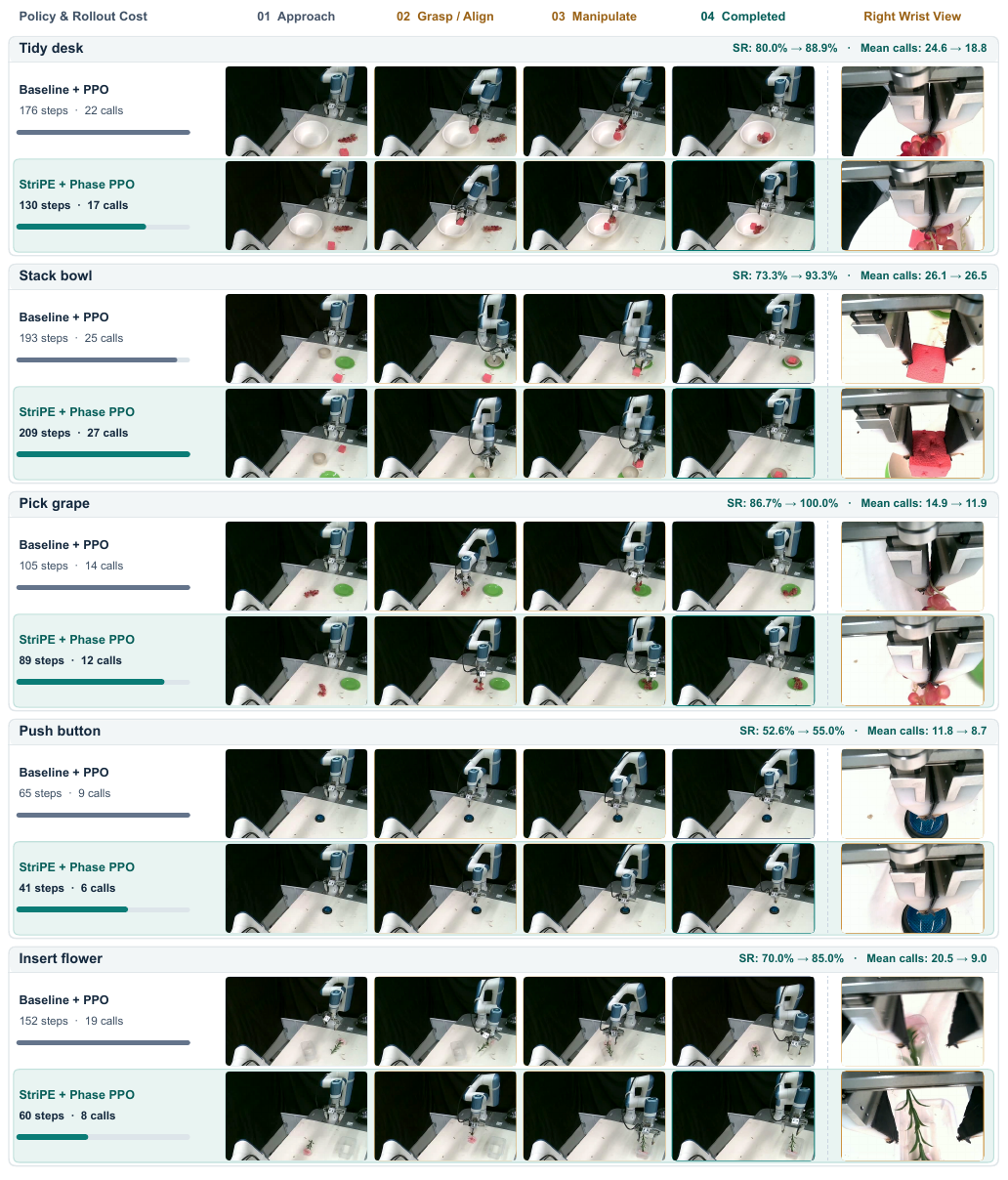}
  \vspace{-0.6em}
  \caption{\textbf{Qualitative real-robot rollouts across all five Dobot X-Trainer tasks ($\pi_{0.5}$, $H=50$, $E=8$ at 30\,Hz).} Paired successful PPO rollouts comparing Baseline + PPO (top row of each task block) against \methodname + Phase PPO (bottom shaded row), showing four third-person stages alongside the right-wrist camera view during contact-rich interaction. \methodname traverses free-space approach and transport in markedly fewer policy calls (e.g., cutting \emph{Insert flower} calls from 19 to 8 in representative rollouts and from 20.5 to 9.0 on average) while improving contact reliability across all five tasks (+11.9 points average SR).}
  \label{fig:supp:real}
\end{figure*}

\paragraph{Qualitative real-robot rollouts.}
\Cref{fig:supp:real} compares paired third-person and right-wrist camera sequences between Baseline + PPO and \methodname + Phase PPO across all five tasks.
During free-space approach and inter-object transport, \methodname advances rapidly in far fewer policy calls (e.g., 8 vs.\ 19 calls on \emph{Insert flower} and 6 vs.\ 9 calls on \emph{Push button}).
As shown in the wrist-camera views, it preserves fine closed-loop precision during contact-critical phases, including stem grasping in \emph{Pick grape}, upright slot alignment in \emph{Insert flower}, and cube-in-bowl placement in \emph{Stack bowl}.

\twocolumn[{
  \suppinlinefloats
\begin{table*}[t]
\centering
\scriptsize
\setlength{\tabcolsep}{2.7pt}
\renewcommand{\arraystretch}{1.08}
\begin{tabular}{@{}l ccc ccc ccc ccc ccc@{}}
\toprule
 & \multicolumn{3}{c}{\mBase{} + PPO} & \multicolumn{3}{c}{\mSpeed{} + PPO} & \multicolumn{3}{c}{\mSkip{} + PPO} & \multicolumn{3}{c}{\mTrim} & \multicolumn{3}{c}{\textbf{\color{rbTealDark}\methodname{} + Phase PPO}} \\
\cmidrule(lr){2-4}\cmidrule(lr){5-7}\cmidrule(lr){8-10}\cmidrule(lr){11-13}\cmidrule(l){14-16}
\hdr{Task} & SR\,\higherbetter & Steps\,\lowerbetter & Calls\,\lowerbetter & SR\,\higherbetter & Steps\,\lowerbetter & Calls\,\lowerbetter & SR\,\higherbetter & Steps\,\lowerbetter & Calls\,\lowerbetter & SR\,\higherbetter & Steps\,\lowerbetter & Calls\,\lowerbetter & SR\,\higherbetter & Steps\,\lowerbetter & Calls\,\lowerbetter \\
\midrule
\multicolumn{16}{@{}l}{\RLpill\;\; \hdr{RoboTwin~2.0}} \\
\softcmidrule{1-16}
Handover block & 90.5 & 311.2 & 19.7 & 89.5 & 205.2 & 13.3 & 93.0 & 215.2 & 14.2 & 89.5 & 320.4 & 20.2 & \best{93.5} & \best{171.2} & \best{10.9} \\
Move can pot & 92.0 & 152.8 & 10.1 & 91.0 & 94.9 & 6.4 & 87.5 & 118.5 & 7.9 & \best{93.0} & 148.9 & 9.8 & \best{93.0} & \best{79.7} & \best{5.3} \\
Move pillbottle pad & 98.5 & 133.3 & 8.8 & \best{100.0} & \best{63.5} & \best{4.3} & 99.0 & 86.9 & 6.0 & 98.0 & 133.1 & 8.9 & 97.0 & 68.8 & 4.6 \\
Pick diverse bottles & \best{90.5} & 131.2 & 8.5 & 84.0 & 105.2 & 6.9 & 86.5 & 107.8 & 7.4 & 88.5 & 136.8 & 8.9 & 86.5 & \best{92.0} & \best{6.0} \\
Pick dual bottles & \best{100.0} & 98.9 & 6.5 & 98.0 & \best{54.9} & \best{3.7} & 98.0 & 65.0 & 4.8 & 98.0 & 106.2 & 7.1 & 93.5 & 66.3 & 4.4 \\
Stamp seal & 92.5 & 147.0 & 9.6 & 92.5 & \best{88.9} & \best{5.9} & \best{96.5} & 100.5 & 6.7 & 95.5 & 137.1 & 9.0 & 92.0 & 91.6 & 6.1 \\
\grouprule
\textcolor{rbMuted}{\emph{6-task SFT init.\ SR}} & \textcolor{rbMuted}{84.8} & \textcolor{rbMuted}{--} & \textcolor{rbMuted}{--} & \textcolor{rbMuted}{77.6} & \textcolor{rbMuted}{--} & \textcolor{rbMuted}{--} & \textcolor{rbMuted}{78.8} & \textcolor{rbMuted}{--} & \textcolor{rbMuted}{--} & \textcolor{rbMuted}{84.8} & \textcolor{rbMuted}{--} & \textcolor{rbMuted}{--} & \textcolor{rbMuted}{74.9} & \textcolor{rbMuted}{--} & \textcolor{rbMuted}{--} \\
\oursrow
\hdr{6-task Average (RL)} & \best{94.0} & 162.4 & 10.5 & 92.5 & \second{102.1} & \second{6.7} & 93.4 & 115.6 & 7.8 & \second{93.8} & 163.8 & 10.7 & 92.6 & \best{94.9} & \best{6.2} \\
\oursrow
\multicolumn{1}{@{}r}{\sub{vs.\ Baseline + PPO}} & & & & & & & & & & & & & \sub{$-$1.4} & \deltarow{$-$42\%} & \deltarow{$-$41\%} \\
\midrule[0.8pt]
\multicolumn{16}{@{}l}{\RLpill\;\; \hdr{RoboCasa-GR1}} \\
\softcmidrule{1-16}
Cup to drawer (close) & 34.0 & 560.4 & 46.9 & 38.0 & 493.0 & 41.3 & 44.0 & 483.4 & 40.5 & 44.0 & 492.4 & 35.7 & \best{64.0} & \best{332.0} & \best{28.0} \\
Placemat to basket & 58.0 & 436.0 & 36.6 & 50.0 & 431.9 & 36.3 & 50.0 & 464.6 & 39.0 & 52.0 & 460.8 & 33.4 & \best{64.0} & \best{356.1} & \best{30.0} \\
Plate to bowl & 40.0 & 512.2 & 42.9 & 60.0 & 399.0 & 33.5 & 42.0 & 507.9 & 42.5 & 48.0 & 466.7 & 33.8 & \best{66.0} & \best{348.0} & \best{29.2} \\
Tray to tiered basket & 54.0 & 451.2 & 37.8 & 48.0 & 448.6 & 37.6 & 50.0 & 466.8 & 39.1 & 54.0 & 440.4 & 31.9 & \best{62.0} & \best{367.7} & \best{30.9} \\
Tray to cardboard box & 56.0 & 414.0 & 34.8 & 50.0 & 418.4 & 35.1 & 46.0 & 459.8 & 38.5 & \best{58.0} & 398.1 & \best{28.9} & \best{58.0} & \best{362.7} & 30.5 \\
Tray to pot & \best{68.0} & \best{356.7} & 30.0 & 48.0 & 451.6 & 37.8 & 58.0 & 416.5 & 35.0 & 58.0 & 405.1 & \best{29.5} & 58.0 & 370.7 & 31.1 \\
\grouprule
\textcolor{rbMuted}{\emph{6-task SFT init.\ SR}} & \textcolor{rbMuted}{49.0} & \textcolor{rbMuted}{--} & \textcolor{rbMuted}{--} & \textcolor{rbMuted}{49.0} & \textcolor{rbMuted}{--} & \textcolor{rbMuted}{--} & \textcolor{rbMuted}{46.3} & \textcolor{rbMuted}{--} & \textcolor{rbMuted}{--} & \textcolor{rbMuted}{49.0} & \textcolor{rbMuted}{--} & \textcolor{rbMuted}{--} & \textcolor{rbMuted}{50.0} & \textcolor{rbMuted}{--} & \textcolor{rbMuted}{--} \\
\oursrow
\hdr{6-task Average (RL)} & 51.7 & 455.1 & 38.2 & 49.0 & \second{440.4} & 36.9 & 48.3 & 466.5 & 39.1 & \second{52.3} & 443.9 & \second{32.2} & \best{62.0} & \best{356.2} & \best{30.0} \\
\oursrow
\multicolumn{1}{@{}r}{\sub{vs.\ Baseline + PPO}} & & & & & & & & & & & & & \deltarow{+10.3} & \deltarow{$-$22\%} & \deltarow{$-$21\%} \\
\bottomrule
\end{tabular}
\vspace{-0.3em}
\caption{\textbf{Per-task RL post-training results across all 12 simulation tasks.} Evaluation of online-selected checkpoints across six RoboTwin~2.0 tasks (200 evaluation episodes per task, 1{,}200 total; matching \cref{tab:robotwin}, right) and six RoboCasa-GR1 tasks (50 evaluation episodes per task, 300 total; matching \cref{tab:gr1}, bottom). Control steps and policy calls average over all episodes, including failures. $^\ddagger$\,PolicyTrim post-trains the Baseline SFT checkpoint with its two-stage horizon-extension and step-saving rewards ($E=16$ on RoboTwin~2.0; $E=14$ on RoboCasa-GR1). Best per row in bold; second-best underlined in the 6-task RL average rows.}
\label{tab:supp:rl_pertask}
\end{table*}

}]

\section{Per-Task Simulation Results}
\label{sec:supp:pertask}

\Cref{tab:supp:rl_pertask,tab:supp:gr1_sft24,tab:supp:rt50_part1,tab:supp:rt50_part2} provide complete per-task results behind \cref{tab:robotwin,tab:gr1}, covering the 12 RL post-training tasks as well as SFT evaluation across all 24 RoboCasa-GR1 tasks (1{,}200 episodes per method) and all 50 RoboTwin~2.0 tasks (10{,}000 episodes per method across Easy and Hard scenes).

\newpage

\section{Discussion and Future Directions}
\label{sec:supp:limitations}

Our study points to two natural extensions.
First, demonstration phases are segmented offline from kinematics via MSK; incorporating online tactile or force-torque feedback to adapt execution stride at test time could further improve reactivity under external disturbances or force-sensitive contact tasks.
Second, extending phase-aware SFT and RL from tabletop manipulation to mobile manipulation, where long navigation transits alternate with dexterous contact, could bring even larger gains in physical throughput.

\begin{table*}[t]
\centering
\footnotesize
\setlength{\tabcolsep}{4.2pt}
\renewcommand{\arraystretch}{1.04}
\begin{tabular}{@{}l ccc ccc ccc ccc@{}}
\toprule
 & \multicolumn{3}{c}{\mBase} & \multicolumn{3}{c}{\mSpeed} & \multicolumn{3}{c}{\mSkip} & \multicolumn{3}{c}{\mOurs} \\
\cmidrule(lr){2-4}\cmidrule(lr){5-7}\cmidrule(lr){8-10}\cmidrule(l){11-13}
\hdr{Task} & SR\,\higherbetter & Steps\,\lowerbetter & Calls\,\lowerbetter & SR\,\higherbetter & Steps\,\lowerbetter & Calls\,\lowerbetter & SR\,\higherbetter & Steps\,\lowerbetter & Calls\,\lowerbetter & SR\,\higherbetter & Steps\,\lowerbetter & Calls\,\lowerbetter \\
\midrule
\multicolumn{13}{@{}l}{\sub{\emph{Articulated appliance manipulation}}} \\
Bottle to cabinet (close) & \best{72.0} & 451.2 & 37.9 & \best{72.0} & \best{344.0} & \best{28.9} & \best{72.0} & 411.5 & 34.6 & 62.0 & 389.3 & 32.7 \\
Can to drawer (close) & 80.0 & 380.9 & 32.1 & 84.0 & 254.3 & 21.5 & 70.0 & 392.1 & 33.0 & \best{90.0} & \best{218.7} & \best{18.6} \\
Cup to drawer (close) & 34.0 & 555.2 & 46.4 & \best{72.0} & \best{292.6} & \best{24.6} & 54.0 & 425.2 & 35.7 & 58.0 & 373.2 & 31.3 \\
Milk to microwave (close) & 50.0 & 513.5 & 43.0 & 54.0 & 431.6 & 36.2 & 54.0 & 461.2 & 38.8 & \best{58.0} & \best{397.9} & \best{33.4} \\
Potato to microwave (close) & 46.0 & 591.5 & 49.5 & \best{54.0} & 495.7 & 41.5 & 44.0 & 568.4 & 47.6 & 52.0 & \best{483.7} & \best{40.5} \\
Wine to cabinet (close) & \best{56.0} & 575.1 & 48.2 & 54.0 & 473.5 & 39.7 & 42.0 & 581.5 & 48.7 & \best{56.0} & \best{460.0} & \best{38.6} \\
\grouprule
\multicolumn{13}{@{}l}{\sub{\emph{Tabletop pick-and-place manipulation}}} \\
Cutting board to basket & 50.0 & 486.5 & 40.7 & 44.0 & 473.1 & 39.6 & 52.0 & 463.1 & 38.9 & \best{58.0} & \best{404.4} & \best{33.9} \\
Cutting board to cardboard box & 34.0 & 542.6 & 45.4 & 48.0 & 433.9 & 36.4 & \best{50.0} & 468.2 & 39.3 & 48.0 & \best{424.1} & \best{35.5} \\
Cutting board to pan & 58.0 & 414.8 & 34.9 & 62.0 & 392.1 & 32.9 & \best{68.0} & 360.0 & 30.3 & 64.0 & \best{345.0} & \best{29.0} \\
Cutting board to pot & 58.0 & 423.3 & 35.5 & 58.0 & 387.4 & 32.5 & 60.0 & 390.3 & 32.8 & \best{64.0} & \best{339.2} & \best{28.6} \\
Cutting board to tiered basket & 38.0 & 539.0 & 45.1 & 40.0 & 489.2 & 40.9 & 44.0 & 505.3 & 42.3 & \best{54.0} & \best{403.4} & \best{33.8} \\
Placemat to basket & \best{54.0} & 475.9 & 39.9 & 50.0 & \best{432.6} & \best{36.3} & \best{54.0} & 459.7 & 38.5 & 42.0 & 478.4 & 40.1 \\
Placemat to bowl & 46.0 & 489.3 & 41.0 & 44.0 & 468.6 & 39.3 & \best{52.0} & 466.5 & 39.1 & 46.0 & \best{451.4} & \best{37.8} \\
Placemat to plate & 58.0 & 424.6 & 35.7 & 64.0 & 351.3 & 29.6 & 62.0 & 383.8 & 32.3 & \best{70.0} & \best{334.6} & \best{28.2} \\
Placemat to tiered shelf & 16.0 & 638.0 & 53.3 & 24.0 & 578.3 & 48.3 & \best{36.0} & \best{537.8} & \best{45.0} & 30.0 & 540.3 & 45.1 \\
Plate to bowl & \best{62.0} & \best{400.5} & \best{33.7} & 50.0 & 419.8 & 35.2 & 54.0 & 430.1 & 36.1 & 56.0 & 415.6 & 34.8 \\
Plate to cardboard box & 52.0 & 457.3 & 38.4 & \best{56.0} & 403.2 & 33.8 & 38.0 & 522.2 & 43.7 & \best{56.0} & \best{399.4} & \best{33.6} \\
Plate to pan & 36.0 & 559.9 & 46.9 & 54.0 & 415.8 & 34.9 & \best{58.0} & 415.8 & 34.9 & 56.0 & \best{415.0} & \best{34.8} \\
Plate to plate & 66.0 & 368.2 & 31.0 & 68.0 & 313.1 & 26.4 & \best{76.0} & \best{308.7} & \best{26.1} & 68.0 & 317.5 & 26.7 \\
Tray to cardboard box & \best{62.0} & 402.6 & 33.8 & \best{62.0} & \best{341.5} & \best{28.7} & 60.0 & 402.2 & 33.8 & 58.0 & 373.0 & 31.3 \\
Tray to plate & 60.0 & 411.9 & 34.6 & 50.0 & 428.4 & 35.9 & 54.0 & 421.6 & 35.4 & \best{62.0} & \best{349.5} & \best{29.4} \\
Tray to pot & 60.0 & 424.7 & 35.7 & 48.0 & 435.9 & 36.6 & \best{62.0} & \best{386.9} & \best{32.6} & 58.0 & 396.3 & 33.3 \\
Tray to tiered basket & \best{60.0} & 413.0 & 34.7 & 48.0 & 435.9 & 36.5 & 56.0 & 452.9 & 38.0 & 54.0 & \best{402.8} & \best{33.8} \\
Tray to tiered shelf & 38.0 & 526.4 & 44.0 & 28.0 & 552.1 & 46.1 & 34.0 & 540.0 & 45.2 & \best{44.0} & \best{483.7} & \best{40.5} \\
\grouprule
\oursrow
\hdr{24-task Average} \sub{(1,200 ep.)} & 51.9 & 477.7 & 40.0 & 53.7 & \second{418.5} & \second{35.1} & \second{54.4} & 448.1 & 37.6 & \best{56.8} & \best{399.8} & \best{33.6} \\
\oursrow
\multicolumn{1}{@{}r}{\sub{vs.\ Baseline}} & & & & & & & & & & \deltarow{+4.9} & \deltarow{$-$16\%} & \deltarow{$-$16\%} \\
\bottomrule
\end{tabular}
\vspace{-0.3em}
\caption{\textbf{Per-task SFT results across all 24 RoboCasa-GR1 tasks.} Success rate (SR, \%), executed control steps, and policy calls ($H=16,\; E=12$) averaged over 50 evaluation episodes per task (1{,}200 episodes per method), including failures, matching \cref{tab:gr1} (top). Best per row in bold; second-best underlined in the summary row.}
\label{tab:supp:gr1_sft24}
\end{table*}

\begin{table*}[t]
\centering
\footnotesize
\setlength{\tabcolsep}{4.2pt}
\renewcommand{\arraystretch}{1.02}
\begin{tabular}{@{}l ccc ccc ccc ccc@{}}
\toprule
 & \multicolumn{3}{c}{\mBase} & \multicolumn{3}{c}{\mSpeed} & \multicolumn{3}{c}{\mSkip} & \multicolumn{3}{c}{\mOurs} \\
\cmidrule(lr){2-4}\cmidrule(lr){5-7}\cmidrule(lr){8-10}\cmidrule(l){11-13}
\hdr{Task} & SR\,\higherbetter & Steps\,\lowerbetter & Calls\,\lowerbetter & SR\,\higherbetter & Steps\,\lowerbetter & Calls\,\lowerbetter & SR\,\higherbetter & Steps\,\lowerbetter & Calls\,\lowerbetter & SR\,\higherbetter & Steps\,\lowerbetter & Calls\,\lowerbetter \\
\midrule
Adjust bottle & 99.5 & 112.7 & 7.5 & 99.0 & 58.9 & 4.3 & 96.5 & 75.9 & 5.6 & \best{100.0} & \best{47.2} & \best{3.4} \\
Beat block hammer & 95.5 & 115.2 & 7.8 & 88.5 & 91.4 & 6.4 & \best{96.0} & 84.1 & 5.8 & 92.5 & \best{73.4} & \best{4.8} \\
Blocks ranking RGB & 97.5 & 432.2 & 27.4 & \best{100.0} & 211.6 & 13.7 & 99.5 & 310.5 & 19.9 & 99.0 & \best{204.8} & \best{13.2} \\
Blocks ranking size & \best{87.5} & 530.3 & 33.6 & 83.0 & 385.4 & 24.5 & 81.5 & 489.5 & 30.9 & 82.5 & \best{379.9} & \best{24.0} \\
Click alarm clock & 3.5 & 388.2 & 24.3 & 54.5 & 202.5 & 13.0 & \best{74.5} & 128.9 & \best{8.5} & 71.5 & \best{128.6} & 8.6 \\
Click bell & 1.0 & 396.6 & 24.8 & 54.5 & 202.6 & 13.1 & \best{97.5} & \best{40.9} & \best{3.0} & 76.0 & 111.5 & 7.5 \\
Dump bin big bin & \best{98.5} & 188.4 & 12.1 & 92.5 & 128.8 & 8.6 & 98.0 & 132.1 & 9.1 & 97.5 & \best{88.8} & \best{6.3} \\
Grab roller & \best{100.0} & 85.7 & 5.7 & \best{100.0} & 42.7 & 3.2 & \best{100.0} & 45.9 & 3.1 & 99.5 & \best{34.3} & \best{2.5} \\
Handover block & \best{86.5} & 330.3 & 20.8 & 81.5 & 259.1 & 16.7 & 83.0 & 283.6 & 18.2 & 83.5 & \best{237.2} & \best{15.0} \\
Handover mic & 96.5 & 219.9 & 14.3 & \best{98.5} & 109.7 & \best{7.4} & 96.5 & 172.1 & 11.3 & 97.0 & \best{108.2} & \best{7.4} \\
Hanging mug & 49.0 & 602.2 & 38.3 & \best{56.0} & \best{482.2} & \best{30.7} & 39.5 & 624.0 & 39.6 & 41.0 & 585.9 & 37.2 \\
Lift pot & \best{100.0} & 95.6 & 6.4 & 99.5 & 59.1 & 4.1 & 7.5 & 384.8 & 24.1 & \best{100.0} & \best{45.9} & \best{3.2} \\
Move can pot & 87.0 & 170.1 & 11.1 & \best{89.0} & \best{103.1} & 7.0 & 76.5 & 154.5 & 10.1 & 86.5 & 103.4 & \best{6.8} \\
Move pillbottle pad & \best{98.5} & 132.9 & 8.8 & 92.5 & 90.4 & 6.0 & 98.0 & 88.7 & 6.1 & 92.5 & \best{84.6} & \best{5.6} \\
Move playing card away & \best{99.0} & 93.5 & 6.3 & 97.5 & 61.3 & 4.4 & \best{99.0} & 65.3 & 4.3 & 98.0 & \best{49.1} & \best{3.5} \\
Move stapler pad & 85.0 & 175.0 & 11.3 & 77.0 & 159.4 & 10.4 & \best{86.0} & 150.8 & 9.9 & 82.5 & \best{125.1} & \best{8.0} \\
Open laptop & 98.0 & 141.0 & 9.3 & \best{99.5} & 74.7 & 5.1 & 94.5 & 141.8 & 9.4 & 99.0 & \best{71.3} & \best{4.9} \\
Open microwave & 51.5 & 964.7 & 60.6 & 76.0 & 539.8 & 34.2 & 70.5 & 750.4 & 47.3 & \best{92.5} & \best{323.0} & \best{20.6} \\
Pick diverse bottles & \best{70.5} & 191.6 & 12.3 & 68.0 & \best{163.0} & \best{10.5} & \best{70.5} & 165.3 & 10.8 & 52.5 & 213.8 & 13.5 \\
Pick dual bottles & \best{79.0} & 165.4 & 10.6 & 71.0 & \best{151.6} & \best{9.7} & 69.5 & 164.1 & 10.7 & 58.0 & 193.6 & 12.2 \\
Place A-to-B left & 95.5 & 137.0 & 9.0 & 93.0 & 90.0 & 6.1 & 92.0 & 110.3 & 7.3 & \best{96.5} & \best{71.1} & \best{4.8} \\
Place A-to-B right & 94.5 & 141.1 & 9.2 & 90.5 & 97.8 & 6.6 & 91.0 & 113.0 & 7.5 & \best{95.0} & \best{75.7} & \best{5.1} \\
Place bread basket & 90.5 & 237.3 & 15.4 & \best{94.5} & \best{128.7} & \best{8.5} & 86.0 & 205.1 & 13.4 & 91.0 & 144.8 & 9.3 \\
Place bread skillet & \best{91.0} & 170.0 & 11.2 & 89.0 & 114.8 & 7.7 & 87.5 & 140.9 & 9.6 & \best{91.0} & \best{98.1} & \best{6.6} \\
Place burger fries & 99.0 & 198.4 & 13.3 & 99.0 & 105.5 & 7.2 & 98.5 & 139.9 & 9.2 & \best{99.5} & \best{96.3} & \best{6.1} \\
\bottomrule
\end{tabular}
\vspace{-0.3em}
\caption{\textbf{Per-task SFT results on RoboTwin~2.0 (Part I: Tasks 1--25).} Success rate (SR, \%), executed control steps, and policy calls ($H=50,\; E=16$) averaged over all 200 evaluation episodes per task (100 Easy + 100 Hard), including failures. Continued in \cref{tab:supp:rt50_part2}.}
\label{tab:supp:rt50_part1}
\end{table*}

\begin{table*}[t]
\centering
\footnotesize
\setlength{\tabcolsep}{4.2pt}
\renewcommand{\arraystretch}{1.02}
\begin{tabular}{@{}l ccc ccc ccc ccc@{}}
\toprule
 & \multicolumn{3}{c}{\mBase} & \multicolumn{3}{c}{\mSpeed} & \multicolumn{3}{c}{\mSkip} & \multicolumn{3}{c}{\mOurs} \\
\cmidrule(lr){2-4}\cmidrule(lr){5-7}\cmidrule(lr){8-10}\cmidrule(l){11-13}
\hdr{Task} & SR\,\higherbetter & Steps\,\lowerbetter & Calls\,\lowerbetter & SR\,\higherbetter & Steps\,\lowerbetter & Calls\,\lowerbetter & SR\,\higherbetter & Steps\,\lowerbetter & Calls\,\lowerbetter & SR\,\higherbetter & Steps\,\lowerbetter & Calls\,\lowerbetter \\
\midrule
Place can basket & 51.5 & 447.6 & 28.4 & 53.0 & 389.1 & 24.7 & \best{70.5} & 306.8 & 19.6 & 69.0 & \best{284.0} & \best{18.1} \\
Place cans plastic box & 98.0 & 219.0 & 14.3 & 94.5 & 147.4 & 9.7 & 98.0 & 147.4 & 9.4 & \best{98.5} & \best{106.5} & \best{6.7} \\
Place container plate & \best{99.5} & 124.7 & 8.2 & \best{99.5} & 62.8 & \best{4.2} & 97.5 & 99.9 & 6.5 & 99.0 & \best{61.7} & \best{4.2} \\
Place dual shoes & 70.5 & 338.9 & 21.7 & 66.5 & 277.5 & 17.8 & \best{81.0} & \best{225.0} & \best{14.6} & 71.0 & 241.1 & 15.5 \\
Place empty cup & 0.5 & 498.3 & 31.9 & 99.5 & 75.3 & 5.2 & 22.0 & 429.1 & 27.5 & \best{100.0} & \best{72.3} & \best{5.0} \\
Place fan & \best{98.0} & 130.9 & 8.7 & 95.5 & 78.7 & 5.2 & 96.0 & 93.8 & 6.3 & 97.5 & \best{60.3} & \best{4.0} \\
Place mouse pad & 78.0 & 195.0 & 12.6 & 66.5 & 191.5 & 12.3 & 81.0 & 150.4 & 9.8 & \best{82.5} & \best{127.0} & \best{8.3} \\
Place object basket & 87.5 & 278.6 & 17.9 & 82.0 & 219.9 & 14.4 & 88.0 & 203.1 & 13.4 & \best{89.5} & \best{158.5} & \best{10.6} \\
Place object scale & \best{96.5} & 132.1 & 8.8 & 92.5 & 94.6 & 6.4 & 92.0 & 112.1 & 7.4 & 94.5 & \best{74.5} & \best{5.2} \\
Place object stand & 95.5 & 131.2 & 8.8 & 95.5 & 77.2 & 5.1 & \best{97.0} & 95.4 & 6.5 & 95.5 & \best{68.4} & \best{4.9} \\
Place phone stand & \best{95.0} & 119.2 & 8.0 & 89.0 & 95.8 & 6.5 & 92.5 & 96.7 & 6.5 & 91.5 & \best{79.4} & \best{5.0} \\
Place shoe & 97.5 & 151.3 & 9.9 & 98.0 & 80.8 & 5.5 & 99.0 & 96.9 & 6.5 & \best{99.5} & \best{64.3} & \best{4.2} \\
Press stapler & 97.5 & 72.9 & 5.1 & 95.0 & 61.6 & 4.2 & 86.5 & 108.7 & 7.4 & \best{99.0} & \best{30.6} & \best{2.2} \\
Put bottles dustbin & 64.5 & 998.1 & 63.0 & \best{67.0} & \best{783.9} & \best{49.6} & 64.5 & 902.7 & 56.7 & 52.5 & 965.4 & 60.9 \\
Put object cabinet & 82.0 & 328.3 & 21.0 & \best{95.5} & 156.8 & 10.3 & 92.0 & 221.3 & 14.4 & 94.5 & \best{137.9} & \best{9.1} \\
Rotate QR code & 83.0 & 179.0 & 11.7 & 85.5 & 125.0 & 8.3 & \best{89.5} & \best{114.5} & \best{7.6} & 84.0 & 117.9 & 7.7 \\
Scan object & 91.0 & 192.1 & 12.6 & 81.5 & 156.9 & 10.2 & \best{93.5} & 122.4 & 8.4 & 92.5 & \best{99.2} & \best{6.9} \\
Shake bottle & \best{99.0} & 91.3 & 6.3 & 98.0 & 57.8 & 3.9 & 97.0 & 76.3 & 5.6 & \best{99.0} & \best{41.8} & \best{3.4} \\
Shake bottle horizontally & \best{100.0} & 85.8 & 6.0 & 99.5 & 48.6 & 3.3 & \best{100.0} & 55.3 & 4.4 & \best{100.0} & \best{34.5} & \best{3.0} \\
Stack blocks three & 79.5 & 583.9 & 36.8 & 71.0 & 504.5 & 31.8 & \best{92.0} & \best{376.4} & \best{24.1} & 75.5 & 448.7 & 28.3 \\
Stack blocks two & 99.0 & 280.1 & 17.8 & \best{100.0} & 142.6 & 9.3 & 99.5 & 198.0 & 12.9 & \best{100.0} & \best{126.9} & \best{8.2} \\
Stack bowls three & 81.0 & 572.0 & 36.0 & 78.5 & 428.7 & 27.0 & \best{87.0} & 435.9 & 27.5 & 81.0 & \best{395.2} & \best{25.0} \\
Stack bowls two & 97.5 & 288.9 & 18.4 & 91.5 & 205.2 & 13.2 & \best{98.5} & 219.5 & 14.0 & 94.0 & \best{177.8} & \best{11.5} \\
Stamp seal & \best{87.0} & 160.8 & 10.4 & 67.5 & 174.2 & 11.1 & 75.0 & 167.4 & 10.8 & 80.0 & \best{127.2} & \best{8.3} \\
Turn switch & 65.5 & 178.2 & 11.5 & 64.5 & 165.8 & 10.6 & 61.5 & 174.9 & 11.1 & \best{66.0} & \best{153.0} & \best{9.9} \\
\grouprule
Easy average \sub{(5,000 ep.)} & 83.4 & 261.5 & 16.8 & 85.5 & \second{178.8} & \second{11.6} & \second{85.7} & 203.6 & 13.2 & \best{87.6} & \best{158.0} & \best{10.3} \\
Hard average \sub{(5,000 ep.)} & 82.5 & 266.3 & 17.1 & \second{85.3} & \second{177.8} & \second{11.6} & 84.0 & 212.1 & 13.7 & \best{87.6} & \best{160.0} & \best{10.4} \\
\oursrow
\hdr{50-task Average} \sub{(10,000 ep.)} & 83.0 & 263.9 & 17.0 & \second{85.4} & \second{178.3} & \second{11.6} & 84.8 & 207.9 & 13.5 & \best{87.6} & \best{159.0} & \best{10.3} \\
\oursrow
\multicolumn{1}{@{}r}{\sub{vs.\ Baseline}} & & & & & & & & & & \deltarow{+4.6} & \deltarow{$-$40\%} & \deltarow{$-$39\%} \\
\bottomrule
\end{tabular}
\vspace{-0.3em}
\caption{\textbf{Per-task SFT results on RoboTwin~2.0 (Part II: Tasks 26--50 and 50-task summary).} Continuation of \cref{tab:supp:rt50_part1}. Bottom rows report macro-averages across all 50 tasks on Easy (5{,}000 episodes), Hard (5{,}000 episodes), and combined evaluation (10{,}000 episodes per method), matching \cref{tab:robotwin} (left). Best per row in bold; second-best underlined in summary rows.}
\label{tab:supp:rt50_part2}
\end{table*}

\end{document}